\documentclass[12pt,a4paper]{article}

\title{\Large Efficient Randomized Sampling for Linear Bandits\\with Optimal Minimax Regret}
\author{\normalsize\textsc{Aditya Gopalan}\thanks{Department of Electrical Communication Engineering, Indian Institute of Science,
Bengaluru, India. Email: \texttt{aditya@iisc.ac.in}}}
\date{}

\usepackage[a4paper, margin=2cm]{geometry}
\usepackage{times}
\usepackage{fancyhdr}
\usepackage{fancybox}
\usepackage{changepage}
\usepackage{hyperref}

\usepackage{xcolor}
\definecolor{ink}{HTML}{162C40}
\definecolor{teal}{HTML}{00665E}
\definecolor{pale}{HTML}{EAF5F3}
\definecolor{muted}{HTML}{40576C}

\usepackage{tocloft}

\usepackage[round,comma]{natbib} \usepackage{appendix} 

\usepackage{algorithm,algorithmic}

\usepackage{graphicx}
\graphicspath{{.}{figs/}}
\usepackage{tikz}
\usetikzlibrary{arrows.meta,decorations.pathreplacing, calc}

\usepackage{amsmath,amsthm,amsfonts,amssymb}
\usepackage{thmtools,thm-restate}
\usepackage{mathletters}

\newcommand{\beq}{\begin{equation}}
\newcommand{\eeq}{\end{equation}}
\newcommand{\beqa}{\begin{eqnarray}}
\newcommand{\eeqa}{\end{eqnarray}}
\newcommand{\beqan}{\begin{eqnarray*}}
\newcommand{\eeqan}{\end{eqnarray*}}
\newcommand{\gaussian}[2]{{\mathcal{N} \left({#1}, {#2} \right)}}

\newtheorem{theorem}{Theorem}
\newtheorem{lemma}{Lemma}
\newtheorem{corollary}{Corollary}

\newtheorem{assumption}{Assumption}
\newtheorem{remark}{Remark}

\newcommand{\argmax}{\mathop{\mathrm{argmax}}}

\newcommand{\norm}[1]{\left\|#1\right\|}

\newcommand{\ip}[2]{\left\langle #1,#2 \right\rangle}
\newcommand{\bydef}{:=}

\newcommand{\ignore}[1]{}
\newcommand{\shortver}[1]{}
\newcommand{\appropto}{\mathrel{\vcenter{
  \offinterlineskip\halign{\hfil$##$\cr
    \propto\cr\noalign{\kern2pt}\sim\cr\noalign{\kern-2pt}}}}}

\newcommand{\Otilde}{\tilde{O}}
\newcommand{\ts}{{\theta^\star}}
\newcommand{\boxit}[1]{\par\begingroup\setlength{\fboxsep}{10pt}\noindent\colorbox{pale}{\begin{minipage}{\dimexpr\linewidth-2\fboxsep\relax}\color{ink}#1\end{minipage}}\par\endgroup}

\newenvironment{mylemma}[1]{

		\begin{minipage}{0.91\textwidth}
			\vspace{2mm}	
			\begin{lemma}[#1]
	}{
\end{lemma}
\vspace{0mm}
\end{minipage}

	}

\newenvironment{mycorollary}[1]{
		
		\begin{minipage}{0.91\textwidth}
			\vspace{2mm}	
			\begin{corollary}[#1]
	}{
\end{corollary}
\vspace{0mm}
\end{minipage}

	}

\newenvironment{mytheorem}[1]{

		\begin{minipage}{0.91\textwidth}
			\vspace{2mm}	
			\begin{theorem}[#1]
	}{
\end{theorem}
\vspace{0mm}
\end{minipage}

	}

\newenvironment{myassumption}[1]{

		\begin{minipage}{0.91\textwidth}
			\vspace{2mm}	
			\begin{assumption}[#1]
	}{
\end{assumption}
\vspace{0mm}
\end{minipage}

	}

\begin{document}

\maketitle

{\it Abstract.}
We give algorithms inspired by Thompson sampling that
achieve $O(d\sqrt{n})$ regret over $n$ rounds for stochastic linear
bandits with arbitrary compact action sets in $\mathbb{R}^d$.
This matches the minimax lower bound and closes a longstanding gap
between the best known frequentist expected regret guarantees for linear Thompson sampling with inflated perturbations, of order $\widetilde{O}(d^{3/2}\sqrt{n})$, and the minimax
rate. Our algorithms retain the computational simplicity of Thompson
sampling, requiring just one call to a linear optimization oracle
per round. To our knowledge, this gives the first computationally efficient
algorithmic strategy attaining the minimax regret rate for general linear bandits
given access to a linear optimization oracle.

\setcounter{tocdepth}{2}
\tableofcontents

\section{Introduction}
\label{sec:intro}

The stochastic linear bandit is one of the simplest reinforcement learning problems in which playing one action can reveal information about many others. At each round $t$, a learner chooses $X_t$ from an action set $K\subseteq\mathbb R^d$ and observes only its noisy reward. The mean reward of an action $x$ is $\langle x,\theta^\star\rangle$, where the unknown parameter $\theta^\star$ is common to all actions. Even an action that is unlikely to be optimal may be worth playing if its reward helps distinguish between two promising alternatives. The learner seeks to minimize the expected cumulative regret over $n$ rounds relative to always playing an optimal action $x^\star$.

Suppose that the actions and $\theta^\star$ have Euclidean norm at most one and that the reward noise is conditionally $1$-sub-Gaussian. It is known that, for $n\geq d^2$, every policy must incur expected regret $\Omega(d\sqrt n)$ on some instance, even on the Euclidean unit ball with standard Gaussian noise \citep{lattimore2020bandit,zhang2025ellipsoids}, owing to information-theoretic limits. Optimistic algorithms such as OFUL \citep{abbasi2011improved} attain this rate up to logarithmic factors. OFUL chooses an action by maximizing an upper confidence bound (UCB) that adds an uncertainty bonus to the estimated reward. Maximising this sum can be NP-hard even over polytopes on which linear optimization is easy \citep{dani2008stochastic}.

If $\theta^\star$ were known, a single linear optimization over $K$ would suffice to choose an optimal action. Randomized sampling retains this simple decision rule by substituting a sampled parameter $\theta_t$ for $\theta^\star$. In Thompson sampling (TS), the learner draws $\theta_t$ from the posterior distribution of $\theta^\star$ given the observations so far \citep{thompson1933,russo2018tutorial}. This idea extends naturally to linear and generalized linear bandits \citep{agrawal-goyal-LinTS,kveton2020generalized}. For general action sets, the best known frequentist regret bound for linear TS with inflated perturbations is $\widetilde O(d^{3/2}\sqrt n)$ \citep{agrawal-goyal-LinTS,abeille2017linear}. This exceeds the minimax rate by a factor of $\sqrt d$, ignoring polylog($n$) factors. Under smoothness and strong convexity assumptions on $K$, \citet{abeille2025when} obtain $O(d\sqrt n\log n)$ regret without inflation. 
Motivated by the search for minimax-optimal perturbations
discussed by \citet{kim2020randomized}, we ask the following
more general question: Can a randomized sampling algorithm attain $O(d\sqrt n)$ expected regret for every fixed compact convex $K$ in the unit ball using just one linear optimization oracle call per round?

We answer this question in the affirmative. Our contributions are as follows.
\begin{enumerate}
    \item \textbf{Performance: Minimax regret with one oracle call.}
    We introduce two randomized sampling algorithms: Staged Gaussian Sampling (StaGS) and Randomly Restarted Gaussian Sampling (RaGS). Under conditionally $\sigma$-sub-Gaussian noise, both satisfy $\mathbb E_{\theta^\star}R_n\leq C(1+\sigma)d\sqrt n$ for every $n\geq 1$ and a universal constant $C$. To our knowledge, these are the first randomized sampling algorithms to attain this log-free rate on general compact convex action sets with one linear oracle call per round. Each uses $O(d^2)$ additional arithmetic operations per round and $O(d^2)$ storage.

    \item \textbf{Algorithmic contribution: Separating estimation from sampling.}
    Both algorithms update the regression statistics and sampling covariance after every play, but refresh the sampling mean only at selected times. StaGS uses stages of doubling length, with the estimate from one stage serving as the mean throughout the next. RaGS decides whether to refresh the mean at the end of each round by tossing an independent coin with a time-dependent success probability. The perturbation scale depends only on the noise bound, and neither algorithm needs to know the horizon.

    \item \textbf{Technical contribution: Using the gain from optimization.}
    Under the sampled linear model, its optimal action $X_t$ improves on $x^\star$ by the quantity $A(\theta_t)=\langle X_t-x^\star,\theta_t\rangle\geq 0$. This gain enters the regret decomposition with a minus sign. We find a nontrivial lower bound on the expected gain by introducing a Gaussian potential. Between mean updates, the initial state and fresh Gaussian draws determine the actions. We can therefore condition on these actions and use Gaussian comparison \citep[cf.][]{davis2026sharp,zhang2026sharp} to bound the cost of the next estimation error by the same potential. The two terms offset each other without any lower bound on the probability of optimism. Finally, tracking the uncertainty along the chosen directions helps avoid the polylog($n$) inflation from a direct application of the elliptical potential lemma.
\end{enumerate}

\subsection{Related Work}

\paragraph{Randomized sampling algorithms.}
\citet{agrawal-goyal-LinTS} and \citet{abeille2017linear} inflate the sampling standard deviation by a factor of $\widetilde O(\sqrt d)$ to keep the probability of optimism (optimal reward under the sampled model $\geq$ true optimal reward) bounded away from zero. \citet{abeille2025when} show how curvature of the action set can ensure sufficient exploration without inflation. For general action sets, \citet{janz2026sharp} obtain $\widetilde O(d^{3/2}\sqrt n)$ regret for linear ensemble sampling with $\Theta(d\log n)$ ensemble members. \citet{kitamura2026randomized} obtain the same order for Absolute TS by making two linear oracle calls per round, one for each sign of the perturbation. Feel-Good TS \citep{zhang2022feelgood} achieves $\widetilde O(d\sqrt n)$ regret for linear bandits by tilting the distribution towards optimistic models, which complicates exact sampling. For generalized linear bandits, \citet{perneczky2026variance} prove a variance-sensitive guarantee after a deterministic, computationally expensive, warm-up that repeatedly maximises a quadratic form over the action set.

\paragraph{Limitations of standard linear TS.}
\citet{hamidi2020frequentist} show that, under prior misspecification, standard linear TS can incur linear regret for horizons exponential in $d$, even with a fixed set of three actions. This range of horizons alone rules out a uniform $O(d\sqrt n)$ guarantee on those instances, although their example leaves the behaviour at longer horizons open. Their example uses parameters of typical norm $\Theta(\sqrt d)$ and a sampler that recentres after every observation. Here $\|\theta^\star\|_2\leq 1$, and in both algorithms rewards collected between mean updates influence only subsequent intervals.

\paragraph{Bayesian regret.}
Bayesian analyses average the (frequentist) regret over a prior measure on $\theta^\star$. In the linear--Gaussian model with prior covariance $\Sigma_0$, noise variance $\sigma^2$ and maximum action norm $r$, \citet{zhu2026prior} bound the Bayesian regret of TS by $\widetilde O(\sigma d\sqrt n+dr\sqrt{\operatorname{tr}(\Sigma_0)})$. The cost of prior uncertainty enters additively. \citet{gouverneur2025infinite} extend the information-theoretic analysis of TS to infinite and continuous action spaces using covering numbers. In contrast, in our frequentist setting, the guarantees hold for each fixed $\theta^\star$ in the unit ball.

\paragraph{Optimism and upper confidence bound algorithms.}
The strategies ConfidenceBall$_2$ \citep{dani2008stochastic} and OFUL \citep{abbasi2011improved} optimize jointly over actions and parameters in a confidence ellipsoid. RandUCB \citep{vaswani2020randucb} randomizes the multiplier of the confidence width while retaining a $\widetilde O(d\sqrt n)$ regret guarantee. In the linear case, \citet{yi2025exploration} recover the same rule by perturbing the features with a matching distribution. The resulting score is generally nonlinear in the action. \citet{luo2025geometry} use a geometric criterion to decide when to switch from TS or a greedy rule to OFUL.

\paragraph{Phased exploration and experimental design.}
The PEGE policy of \citet{rusmevichientong2010linearly} alternates exploration along fixed directions with increasingly long periods of greedy play. Phased elimination \citep[Chapter~22]{lattimore2020bandit} uses a $G$-optimal design to control prediction error uniformly over the surviving actions, an idea also used in best-arm identification \citep{soare2014best}. \citet{wang2026elimination} obtains $O(d\sqrt n)$ expected regret for arbitrary fixed compact action sets by allowing larger failure probabilities in later phases, when the surviving actions have smaller gaps. This requires a fresh design over the surviving set at each phase, computing which may not be efficient. StaGS uses the same linear oracle over the original set $K$ throughout.

\paragraph{Ellipsoidal action sets.}
For a known ellipsoid, \citet{zhang2025ellipsoids} give a computationally efficient, minimax-optimal policy without logarithmic losses. Their Explore-Explore-Then-Commit (E2TC) algorithm first estimates the norm of $\theta^\star$ induced by the ellipsoid. This estimate determines how long to explore before committing to a single action. \\

\noindent \textit{Organization of the paper.}
Section~\ref{sec:setting} introduces the linear bandit model and
notation. In Section~3, we revisit the Thompson Sampling analysis of
\citet{abeille2017linear}, highlighting its limitations and
motivating our approach. Section~4 develops the design of StaGS
and RaGS and outlines the key ideas underlying their regret
guarantees. The complete proofs are deferred to the appendices.

\section{Problem Setting and Notation}
\label{sec:setting}
We use $\ip{a}{b}$ to denote the (standard) inner product of vectors $a, b \in \R^d$, and $\norm{a}_2 \bydef \sqrt{\ip{a}{a}}$ for the norm of $a \in \R^d$. The multivariate normal distribution with mean vector $\mu$ and covariance matrix $\Sigma$ is denoted by $\gaussian{\mu}{\Sigma}$. For symmetric matrices,
$A\succeq B$ means that $A-B$ is positive semidefinite. For $V\succ0$,
write $\|u\|_V=\sqrt{u^\top Vu}$ and let $V^{-1/2}$ denote the symmetric
positive definite square root of $V^{-1}$. We write
$\|\cdot\|_{\mathrm{op}}$ for the Euclidean operator norm.

The learner knows a fixed, nonempty, compact and convex action set
$K\subset\mathbb R^d$, with $\sup_{x\in K}\|x\|_2\leq1$. The learner has access
to an exact linear optimization oracle with a fixed measurable choice of
maximizer. For $u\in\mathbb R^d$, write
\[
  J(u)=\max_{x\in K}\langle x,u\rangle,\qquad
  x(u)\in\arg\max_{x\in K}\langle x,u\rangle .
\]
In other words, $J$ is the support function of the convex set $K$. Let $\ts\in\R^d$ be the true linear model weight parameter with \(\norm{\ts}_2\le1\). Fix an optimal action
$x^\star=x(\theta^\star)$ for the analysis.

In algorithms where the learner also uses a private independent coin-toss $C_t$ drawn at
the end of a round $t\geq1$, we define the
information available before round $t$ to be
\[
  \mathcal F_{t-1}=\sigma(X_s,Y_s,C_s:1\leq s<t),\qquad
  \mathbb E_t[\,\cdot\,]=\mathbb E[\,\cdot\mid\mathcal F_{t-1}].
\]
(We put $C_t \equiv 0$ if no such coins are used.) Here $\mathcal F_0$ is trivial. This history
determines the current state of the algorithm. The learner chooses $X_t\in K$ using this history and
fresh private randomness. In our algorithms, a fresh
$G_t\sim\mathcal N(0,I_d)$, independent of the preceding history,
determines the sampled parameter $\theta_t$ given the state, and
$X_t=x(\theta_t)$.

After the action is chosen, the learner observes
$Y_t=\langle X_t,\theta^\star\rangle+W_t$. Put
\[
  \mathcal H_t=\mathcal F_{t-1}\vee\sigma(X_t),\qquad
  \mathcal B_t=\mathcal H_t\vee\sigma(Y_t).
\]
($\mathcal F_{t-1}$ records the history before round $t$,
$\mathcal H_t$ additionally records the chosen action $X_t$,
and $\mathcal B_t$ further includes the observed reward $Y_t$,
before any end-of-round coin toss.)

The learner knows an upper bound $\sigma\geq0$ on the conditional
sub-Gaussian scale. The noise is conditionally centred with variance
proxy $\sigma^2$. Specifically, for every $t\geq1$ and
$\lambda\in\mathbb R$, almost surely,
\begin{equation}
  \mathbb E[W_t\mid\mathcal H_t]=0,\qquad
  \mathbb E[\exp(\lambda W_t)\mid\mathcal H_t]
       \leq \exp(\lambda^2\sigma^2/2).
  \label{eq:bandit-noise}
\end{equation}
The conditional noise law may depend on the history and the current
action. We do not require independence of the noises across rounds.

The cumulative (pseudo) regret of the learner after $n$ rounds is defined as the sum of instantaneous per-round regrets $$R_n \bydef \sum_{t=1}^n r_t =  \sum_{t=1}^n \left( J(\ts) - \ip{X_t}{\ts} \right).$$

\section{Background: Analysis of \cite{abeille2017linear}}
It is instructive to recapitulate the essential principles behind the approach of \citet{abeille2017linear} to analyze a version of the classic Thompson sampling algorithm \citep{thompson1933}. 

Recall that the algorithm we seek to design is a randomized sampling algorithm, meaning that at each time $t$ it plays an action $X_t \in \argmax_{x \in K} \ip{x}{\theta_t}$ for an appropriately sampled model parameter $\theta_t$.

\noindent {\bf Basic Regret Decomposition.}
The insightful analysis of \citet{abeille2017linear} begins with the following decomposition of the instantaneous regret at round $t$, obtained by adding and subtracting the optimal value $J(\theta_t)$ of the sampled model:
\begin{align}
    r_t &\bydef J(\ts) - \ip{X_t}{\ts} \nonumber\\
    &= \underbrace{J(\ts) - J(\theta_t)}_{r_t^{\text{TS}}}
    + \underbrace{\ip{X_t}{\theta_t-\ts}}_{r_t^{\text{RLS}}}.
    \label{eqn:al-decomposition}
\end{align}
The two terms in this decomposition present rather different challenges in bounding the cumulative regret. The second term, $r_t^{\text{RLS}}$, represents the prediction error of the sampled model along the direction of the action actually played by the algorithm. Writing $\widehat{\theta}_t$ for the regularized least squares (RLS) estimate of $\ts$ at the beginning of round $t$, we have
\[
    r_t^{\text{RLS}}
    = \ip{X_t}{\widehat{\theta}_t-\ts}
    + \ip{X_t}{\theta_t-\widehat{\theta}_t}.
\]
Standard concentration arguments for the RLS estimator, together with an appropriate choice of the sampling distribution, ensure that, with high probability,
\[
    \norm{\widehat{\theta}_t-\ts}_{V_t} \leq \beta_t,
    \qquad
    \norm{\theta_t-\widehat{\theta}_t}_{V_t} \leq \Gamma_t,
\]
where $V_t$ denotes the regularized design matrix at the beginning of round $t$. Consequently,
\[
    r_t^{\text{RLS}} \leq (\beta_t+\Gamma_t)\norm{X_t}_{V_t^{-1}}.
\]
The significance of this bound is that the statistical width appearing on the right-hand side is evaluated along precisely the direction in which the design matrix is subsequently updated, i.e., $V_{t+1}=V_t+X_tX_t^\top$. The cumulative contribution of this term can therefore be controlled using the elliptical potential lemma \citep[Lemma~19.4]{lattimore2020bandit}, irrespective of the particular sequence of actions selected by the algorithm.

The principal difficulty lies in controlling the first term, $r_t^{\text{TS}}$, which measures the shortfall in the optimal value of the sampled model relative to that of the true model. To appreciate this difficulty, a direct application of the convexity of $J$ at $\ts$ gives
\begin{align*}
    r_t^{\text{TS}}
    &= J(\ts)-J(\theta_t)\\
    &\leq \ip{x^\star}{\ts-\theta_t}\\
    &\leq (\beta_t+\Gamma_t)\norm{x^\star}_{V_t^{-1}},
\end{align*}
where $x^\star \in \argmax_{x\in K}\ip{x}{\ts}$. Unlike the width $\norm{X_t}_{V_t^{-1}}$ appearing in the bound on $r_t^{\text{RLS}}$, the width $\norm{x^\star}_{V_t^{-1}}$ is evaluated along the unknown optimal action, a direction along which the algorithm is under no obligation to acquire information. The elliptical potential lemma thus offers no immediate means of controlling its cumulative contribution.

The key idea of \citet{abeille2017linear} is to exploit the freedom to linearize $J$ at any {\em optimistic} model parameter $\theta'$, i.e., one satisfying $J(\theta')\geq J(\ts)$. Indeed, for any such $\theta'$ and corresponding optimal action $X'\in\argmax_{x\in K}\ip{x}{\theta'}$, we have
\begin{align}
    r_t^{\text{TS}}
    &\leq J(\theta')-J(\theta_t) \nonumber\\
    &\leq \ip{X'}{\theta'-\theta_t} \nonumber\\
    &\leq \norm{X'}_{V_t^{-1}}\norm{\theta'-\theta_t}_{V_t}.
    \label{eqn:al-optimism}
\end{align}
In particular, if both $\theta'$ and $\theta_t$ belong to the sampling ellipsoid
\[
    \mathcal E_t^{\text{TS}}
    \bydef \left\{\theta\in\R^d:
    \norm{\theta-\widehat{\theta}_t}_{V_t}\leq\Gamma_t\right\},
\]
then $r_t^{\text{TS}}\leq 2\Gamma_t\norm{X'}_{V_t^{-1}}$.

The advantage of this argument is that it suffices for the algorithm to sample optimistic parameters sufficiently frequently. To see this, suppose that, conditional on the history preceding round $t$, the sampling distribution assigns probability at least $p_0>0$ to the set of optimistic parameters in $\mathcal E_t^{\text{TS}}$. Since \eqref{eqn:al-optimism} holds for {\em every} such reference parameter $\theta'$, averaging the resulting bound over an independent draw from the sampling distribution conditioned on this set yields, on the relevant concentration events,
\[
    r_t^{\text{TS}}
    \leq \frac{2\Gamma_t}{p_0}
    \mathbb E_t\left[\norm{X_t}_{V_t^{-1}}\right],
\]
where $\mathbb E_t$ denotes expectation conditional on the history preceding the sampling of $\theta_t$. Thus, the contribution of $r_t^{\text{TS}}$, even on rounds when the sampled model is pessimistic, can be controlled in terms of the expected statistical width of the action actually played. A martingale concentration argument and the elliptical potential lemma then suffice to bound its cumulative contribution.

To guarantee a dimension-independent lower bound on the probability of optimism, \citet{abeille2017linear} employ a sampling distribution with an inflated perturbation scale. Up to logarithmic factors, their construction yields $\beta_t=\Otilde(\sqrt d)$ and $\Gamma_t=\Otilde(\sqrt d\,\beta_t)=\Otilde(d)$. Together with the $\Otilde(\sqrt{dn})$ bound on the cumulative statistical widths of the played actions, this leads to their $\Otilde(d^{3/2}\sqrt n)$ regret guarantee.

\medskip
\noindent {\bf A perspective motivating our approach.}
An important feature of the decomposition \eqref{eqn:al-decomposition} is that both $r_t^{\text{TS}}$ and $r_t^{\text{RLS}}$ are signed quantities. Bounding their contributions {\em separately} can be loose, obscuring potential cancellations between them. Moreover, the convexity inequality used to control $r_t^{\text{TS}}$ itself admits a potentially useful remainder. Indeed, linearizing $J$ at the true parameter $\ts$, we have the exact identity

\boxit{\begin{equation}
    r_t^{\text{TS}}
    = \ip{x^\star}{\ts-\theta_t}
    - \underbrace{\left(J(\theta_t)-\ip{x^\star}{\theta_t}\right)}_{A(\theta_t) \geq 0}.
    \label{eqn:rtTS-remainder}
\end{equation}
}

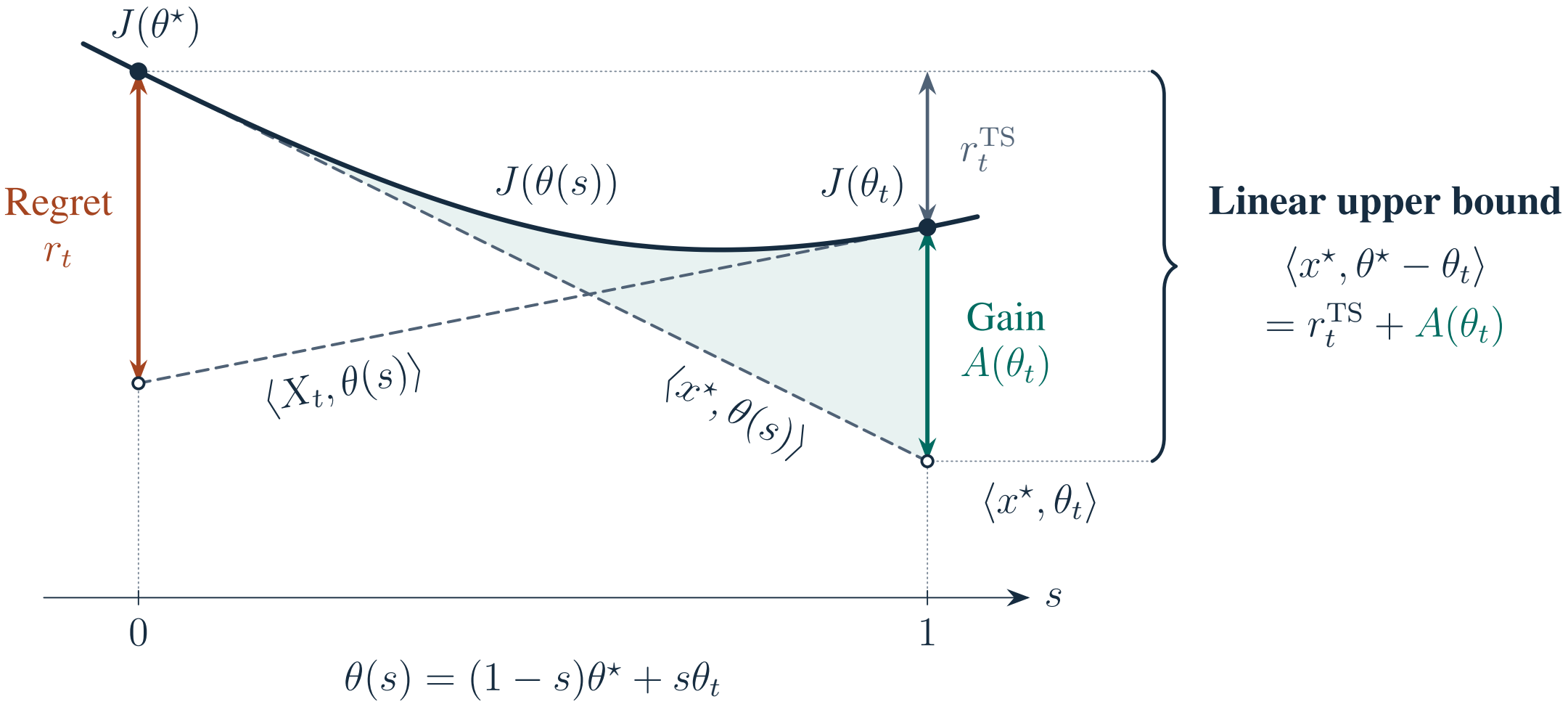
\begin{figure}[htbp]
\centering
\definecolor{gainInk}{HTML}{162C40}
\definecolor{gainTeal}{HTML}{006C61}
\definecolor{gainRust}{HTML}{A54521}
\definecolor{gainGrey}{HTML}{506276}
\resizebox{0.85\linewidth}{!}{\begin{tikzpicture}[
    x=8.15cm,y=8.05cm, font=\normalsize, text=gainInk,
    line cap=round,line join=round,
    guide/.style={draw=gainGrey!75,thin,densely dotted},
    support/.style={draw=gainGrey,line width=.85pt,
                    dash pattern=on 3.5pt off 2.3pt},
    gap/.style={line width=1.25pt,
                {Stealth[length=2.4mm]}-{Stealth[length=2.4mm]}},
    markpt/.style={circle,fill=gainInk,inner sep=1.85pt},
    declare function={gaincurve(\s)=.45-.10*\s
                      +sqrt(.16*(1-\s)^2+.09*(\s)^2);}]
\coordinate (truth)  at (0,.85);
  \coordinate (sample) at (1,.65);
  \coordinate (base)   at (1,.35);
  \coordinate (top)    at (base |- truth);
  \coordinate (bracex) at (1.285,0);
  \coordinate (upper)  at (bracex |- truth);
  \coordinate (lower)  at (bracex |- base);

\draw[gainInk,thin,-{Stealth[length=2.4mm]}]
    (-.12,.175) -- (1.13,.175) node[right] {$s$};
  \foreach \u/\v in {0/.45,1/.35}{
    \draw[guide] (\u,.175) -- (\u,\v);
    \draw[gainInk] (\u,.184) -- (\u,.166) node[below] {$\u$};}
  \node[below=14pt] at (.5,.175)
    {$\theta(s)=(1-s)\theta^\star+s\theta_t$};
  \draw[guide] (truth) -- (upper);
  \draw[guide] (base) -- (lower);
  \node[below=2pt] at (1.143,.35) {$\langle x^\star,\theta_t\rangle$};

\fill[gainTeal!9] (truth)
    -- plot[domain=0:1,samples=101,variable=\s] (\s,{gaincurve(\s)})
    -- (base) -- cycle;
  \draw[support] (truth) -- (base)
    node[pos=.78,sloped,below=2pt] {$\langle x^\star,\theta(s)\rangle$};
  \draw[support] (0,.45) -- (sample)
    node[pos=.25,sloped,below=2pt] {$\langle X_t,\theta(s)\rangle$};
  \draw[gainInk,line width=1.4pt]
    plot[domain=-.07:1.065,samples=121,variable=\s] (\s,{gaincurve(\s)});
  \node[above=4pt] at (.53,{gaincurve(.53)}) {$J(\theta(s))$};

\draw[gap,gainRust] (0,.45) -- (truth)
    node[midway,left=3pt,align=center,text=gainRust] {Regret\\[-1pt]$r_t$};
  \draw[gap,gainGrey,line width=1pt] (sample) -- (top)
    node[midway,right=5pt,text=gainGrey] {$r_t^{\mathrm{TS}}$};
  \draw[gap,gainTeal] (base) -- (sample)
    node[midway,right=5pt,align=center,text=gainTeal] {Gain\\[-1pt]$A(\theta_t)$};
  \node[markpt,label={[xshift=5pt]above:{$J(\theta^\star)$}}] at (truth) {};
  \node[markpt,label=above left:{$J(\theta_t)$}] at (sample) {};
  \foreach \p in {(0,.45),(base)}
    \draw[gainInk,fill=white,line width=.8pt] \p circle[radius=1.65pt];

\draw[gainInk,line width=1pt,decorate,
        decoration={brace,amplitude=7pt}]
    (upper) -- (lower)
    node[midway,right=12pt,align=center] {
      \textbf{Linear upper bound}\\[4pt]
      $\langle x^\star,\theta^\star-\theta_t\rangle$\\[3pt]
      $= r_t^{\mathrm{TS}}+\textcolor{gainTeal}{A(\theta_t)}$};
\end{tikzpicture}}
\caption[The linear upper bound and the optimization gain]{\small
\textbf{The linear upper bound and the optimization gain.}
The brace spans the upper bound on $r_t^{\mathrm{TS}}$ obtained by
linearizing $J$ at $\theta^\star$, as discussed by
\citet[Sec.~6]{abeille2017linear}. The green segment is the gain
$A(\theta_t)=J(\theta_t)-\langle x^\star,\theta_t\rangle$ that our
analysis subtracts from this bound. For the pessimistic draw shown,
$r_t^{\mathrm{TS}}=0.50-0.30=0.20$.}
\label{fig:optimization-gain}
\end{figure}

The quantity in parentheses measures the improvement in the sampled objective obtained by playing its maximizing action $X_t$ in place of $x^\star$ (see Fig. \ref{fig:optimization-gain} for an illustration of this gain relative to the loose bound $\ip{x^\star}{\ts-\theta_t}$). Retaining this quantity in \eqref{eqn:al-decomposition} gives
\begin{equation}
    r_t
    = \ip{X_t-x^\star}{\theta_t-\ts}
    - \left(J(\theta_t)-\ip{x^\star}{\theta_t}\right).
    \label{eqn:regret-optimization-gain}
\end{equation}
This observation motivates the following question. Can one design the estimation and sampling procedures jointly so that the improvement in the sampled objective (the term in parentheses above) admits a sufficiently strong quantitative {\em lower bound} to compensate for the regret incurred due to statistical estimation errors? As we shall see, an appropriate separation of the estimation and sampling procedures makes such a compensation possible, both between the two terms in \eqref{eqn:al-decomposition} at a given round and across successive rounds of interaction, without requiring a uniform lower bound on the probability of optimism.

\section{Algorithms and Regret Analysis}
This section develops two randomized Gaussian sampling algorithms
that achieve minimax-optimal regret. Both algorithms update the
regression statistics and the sampling covariance after every
observation, while refreshing the sampling mean only at selected
times. The first algorithm, StaGS, which constitutes our main
contribution, refreshes the sampling mean at the end of stages of
geometrically increasing lengths. The second algorithm, RaGS,
randomizes the refresh times using independent Bernoulli trials
with suitably chosen time-dependent success probabilities.
Both algorithms require a single linear optimization oracle call
over $K$, $O(d^2)$ additional arithmetic operations per round and $O(d^2)$ storage.

\subsection{Staged Gaussian Sampling (StaGS)}

The key idea underlying StaGS (Algorithm~\ref{alg:stagedgs})
is to separate the observations used to determine the sampling
mean from those used to adapt the sampling covariance. The
algorithm operates in stages of doubling lengths, with the
regularized least-squares estimate obtained at the end of each
stage serving as the sampling mean throughout the next.
The regression statistics are reinitialized at the beginning
of each stage. Consequently, conditional on the history at the
start of a stage, the sequence of actions played during that
stage is determined entirely by the fresh Gaussian draws.
This property will be crucial to our regret analysis.

\begin{algorithm}[htbp]
	\caption{{\bf Sta}ged {\bf G}aussian {\bf S}ampling for linear bandits (StaGS)} \label{alg:stagedgs}
	\begin{algorithmic}[1]
		\STATE {\bf Input:} Dimension $d$, Action set $K \subset \R^d$, noise subgaussianity $\sigma \geq 0$
		\STATE {\bf Init:}
		$\kappa = \max\left\{\sqrt{\pi/2},\, 2\sigma\right\}$, $\eta = 4\kappa$, mean estimate $h_0 = 0 \in \Real^d$

		\FOR {stage $j = 0, 1, 2, \ldots$}
			\STATE Reset $V = I_d$, $b = 0 \in \Real^d$.
            \STATE Set the stage length $n_j = d^2 \cdot 2^j$.
			\FOR {global round $t=d^2(2^j-1)+1,\ldots,d^2(2^{j+1}-1)$}
				\STATE Sample $\theta_t \sim \gaussian{h_j}{\eta^2 V^{-1}}$.
				\STATE Play $X_t=x(\theta_t)$ and observe $Y_t$.
				\STATE Update the current stage's regression:
				\begin{align*}
					V &\leftarrow V + X_t X_t^T, \\
					b &\leftarrow b + X_t Y_t.
				\end{align*}
			\ENDFOR
			\STATE Compute the next stage's mean estimate based on this stage's observations: $h_{j+1} = V^{-1} b$.
		\ENDFOR
	\end{algorithmic}
\end{algorithm}

\begin{remark}[Computational overhead]
Sampling from the Gaussian
distribution in Algorithm~\ref{alg:stagedgs} can be implemented
by maintaining a factor of the inverse precision matrix ($V^{-1}$) using
the rank-one update described in Algorithm~\ref{alg:onlinegs},
requiring $O(d^2)$ arithmetic operations per round.    
\end{remark}

Our main result is the following regret bound for StaGS:

\begin{restatable}[Expected regret of StaGS]{theorem}{staGSRegret}
\label{thm:stagedgs}
Under the assumptions of Section~\ref{sec:setting}, run StaGS (Algorithm~\ref{alg:stagedgs}) with
$\kappa=\max\{\sqrt{\pi/2},2\sigma\}$ and $\eta=4\kappa$.
There is a universal constant $C$ such that, for every integer
$n\geq1$, its expected pseudo-regret satisfies
\[
    \mathbb E_{\ts} R_n
    \leq C(1+\sigma)d\sqrt n .
\]
\end{restatable}

The complete proof of the theorem is given in Appendix~\ref{app:stagedgs}. We provide a sketch of the argument and the associated design philosophy here, against the backdrop of the analysis of \cite{abeille2017linear}.

\subsubsection{Deriving the staged Gaussian sampling scheme}

Our starting point is the regret decomposition of \citet{abeille2017linear} in \eqref{eqn:al-decomposition}, which we recall here for convenience:

\boxit{
\[
    r_t
    =\underbrace{J(\ts)-J(\theta_t)}_{r_t^{\text{TS}}}
    +\underbrace{\ip{X_t}{\theta_t-\ts}}_{r_t^{\text{RLS}}}.
\]
}

As discussed earlier, the principal difficulty in their analysis lies in controlling the cumulative contribution of $r_t^{\text{TS}}$, which motivates the design of a sampling distribution that guarantees a sufficiently large probability of optimism. We revisit this decomposition with a view to exploiting the signed nature of its two constituent terms. In particular, we seek to understand whether the randomization inherent in the sampling procedure can itself produce a sufficiently favourable contribution to the first term to compensate for the statistical errors incurred in estimating $\ts$. 

\paragraph{Extracting a favourable contribution from $r_t^{\text{TS}}$.}
Consider a round $t$ in stage $j$ of StaGS. Write $V_t$ for the precision matrix immediately preceding the sampling operation, $e_j=h_j-\ts$ for the error in the sampling mean, and $g_t=V_t^{-1/2}G_t$, so that
\[
    \theta_t=\ts+e_j+\eta g_t.
\]
Let $\mathbb E_t$ denote expectation conditional on the history immediately preceding the draw of $G_t$. For the moment, we leave the exploration scale $\eta$ unspecified.

Recall, from the discussion leading up to equation \eqref{eqn:rtTS-remainder}, that our objective is to
obtain a quantitative lower bound on the improvement in the
sampled objective appearing in the regret term $r_t^{\text{TS}}$. To this end, define
\[
    A(\theta)\bydef J(\theta)-\ip{x^\star}{\theta}.
\]
$A$ is a nonnegative convex function satisfying
$A(\ts)=0$. From \eqref{eqn:rtTS-remainder}, after taking a conditional expectation, note that the TS term in the regret decomposition satisfies
\[
    \mathbb E_t r_t^{\text{TS}}
    =-\ip{x^\star}{e_j}-\mathbb E_t A(\theta_t).
\]
The difficulty in lower-bounding $\mathbb E_t A(\theta_t)$
lies in the presence of the statistical estimation error $e_j$ in the
sampling mean. We would like to isolate the contribution to
this improvement arising from the Gaussian perturbation itself,
while accounting separately for the effect of the estimation
error.

\begin{figure}[tbp]
\centering
\definecolor{midInk}{HTML}{162C40}
\definecolor{midTeal}{HTML}{006C61}
\resizebox{.6\linewidth}{!}{\begin{tikzpicture}[
    text=midInk, line cap=round,
    vector/.style={midInk,line width=.9pt},
    point/.style={circle,inner sep=1.8pt,fill=midInk}]
\def\noiseScale{0.20}
  \begin{scope}[rotate=25] \coordinate (S) at (0,0);               \coordinate (R) at (-3.8,2.15);         \coordinate (T) at ($(S)!-1!(R)+\noiseScale*(1.5,5.8)$);
    \coordinate (M) at ($(R)!.5!(T)$);      \end{scope}

\draw[midInk!75,line width=.8pt] (R) -- (T);
  \foreach \p in {.25,.75}
    \draw[midInk,line width=.9pt]
      ($(R)!\p!(T)!3pt!90:(T)$) -- ($(R)!\p!(T)!3pt!-90:(T)$);

\draw[vector] (S) -- (R) node[midway,below=3pt] {$-e_j$};
  \draw[vector] (S) -- (T) node[midway,below=3pt] {$e_j+\eta g_t$};
\foreach \Q in {R,T}
    \draw[vector,-{Stealth[length=2.1mm,width=1.5mm]}]
      (S) -- ($(S)!.64!(\Q)$);
  \draw[midTeal,-{Stealth[length=1.75mm,width=1.35mm]},
        shorten >=1.7pt,line width=1.05pt] (S) -- (M);

  \node[point,label=below:{$\theta^\star$}] at (S) {};
  \node[point,label=left:{$\theta^\star-e_j$}] at (R) {};
  \node[point,label=right:{$\theta_t$}] at (T) {};
  \node[point,fill=midTeal,inner sep=2.0pt,
        label={[text=midTeal]above=3pt:{$\theta^\star+\frac{\eta}{2}g_t$}}]
        at (M) {};
\end{tikzpicture}}
\caption[The perturbed midpoint in parameter space]{\small
\textbf{The perturbed midpoint for lower-bounding $A(\theta_t)$.} Averaging the displacements
$-e_j$ and $e_j+\eta g_t$ from $\theta^\star$ cancels the estimation
error and leaves half the Gaussian perturbation.}
\label{fig:perturbed-midpoint}
\end{figure}
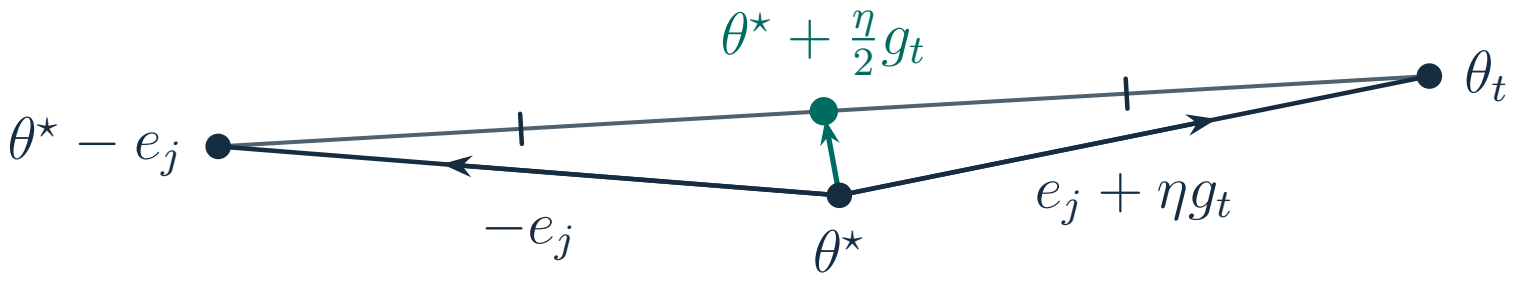

To achieve this, consider the parameter $\ts-e_j$ obtained by
reflecting the sampling mean $h_j$ about $\ts$. Since
\[
    \frac{\theta_t+(\ts-e_j)}{2}
    =\ts+\frac{\eta}{2}g_t,
\]
convexity of $A$ gives
\[
    A(\theta_t)
    \geq 2A\left(\ts+\frac{\eta}{2}g_t\right)
    -A(\ts-e_j).
\]
Figure \ref{fig:perturbed-midpoint} illustrates the averaging operation over opposite displacements from the true parameter $\ts$ to cancel the estimation error term.  

Thus, the improvement in the actual sampled objective admits
a nontrivial lower bound in terms of the corresponding improvement under
a hypothetical Gaussian perturbation centred at the true
parameter (first term above), at the expense of a penalty depending on the
estimation error (second term above). Taking conditional expectations and using
$\mathbb E_t g_t=0$, we obtain
\begin{align*}
    \mathbb E_t A(\theta_t)
    \geq {}&
    2\underbrace{\left[
    \mathbb E_t J\left(\ts+\frac{\eta}{2}g_t\right)-J(\ts)
    \right]}_{\geq 0}
    -A(\ts-e_j).
\end{align*}
The favourable quantity in parentheses can be interpreted as the Jensen (convexity) 
gap associated with evaluating $J$ at a Gaussian perturbation
of $\ts$. Substituting into the expression for
$\mathbb E_t r_t^{\text{TS}}$ and expanding $A(\ts-e_j)$ we get
\begin{align}
    \mathbb E_t r_t^{\text{TS}}
    \leq {}&
    -2\left[
    \mathbb E_t J\left(\ts+\frac{\eta}{2}g_t\right)-J(\ts)
    \right]
    +J(\ts-e_j)-J(\ts).
    \label{eqn:ts-midpoint}
\end{align}

To examine the difference term $J(\ts-e_j)-J(\ts)$ more closely, write $D_x=x-x^\star$ and $\Delta_x=\ip{x^\star-x}{\ts}$ for $x\in K$. Then
\begin{align*}
    J(\ts-e_j)-J(\ts)
    &=\max_{x\in K}\left\{\ip{x}{\ts-e_j}-\ip{x^\star}{\ts}\right\}\\
    &=-\ip{x^\star}{e_j}
    +\max_{x\in K}\left\{-\ip{e_j}{D_x}-\Delta_x\right\}.
\end{align*}
Substituting into \eqref{eqn:ts-midpoint}, we obtain
\begin{align}
    \mathbb E_t r_t^{\text{TS}}
    \leq {}&
    -2\left[
    \mathbb E_t J\left(\ts+\frac{\eta}{2}g_t\right)-J(\ts)
    \right]
    -\ip{x^\star}{e_j} \nonumber\\
    &+\max_{x\in K}\left\{-\ip{e_j}{D_x}-\Delta_x\right\}.
    \label{eqn:staged-ts-bound}
\end{align}

\paragraph{Controlling $r_t^{\text{RLS}}$ and the first cancellation.}
We now turn to the second term in the regret decomposition. Expanding the sampled parameter about $\ts$, we have
\begin{align}
    r_t^{\text{RLS}}
    &=\ip{X_t}{e_j+\eta g_t}\nonumber\\
    &=\eta\ip{g_t}{X_t}+\ip{x^\star}{e_j}
    +\ip{e_j}{D_{X_t}}.
    \label{eqn:staged-rls-expansion}
\end{align}
Observe that the prediction error $\ip{x^\star}{e_j}$ along the unknown optimal action {\em appears with opposite signs} in \eqref{eqn:staged-ts-bound} and \eqref{eqn:staged-rls-expansion}. It will therefore cancel upon adding the two expressions. This key { cancellation obviates the need to control the statistical width of $x^\star$ directly}.

To handle the remaining estimation error term, we make use of the fact that the suboptimality gap of the selected action is precisely the instantaneous regret, i.e., $\Delta_{X_t}=r_t$. Subtracting and adding half of this gap gives
\begin{align}
    \ip{e_j}{D_{X_t}}
    &=\left(\ip{e_j}{D_{X_t}}-\frac{\Delta_{X_t}}{2}\right)
    +\frac{r_t}{2} \leq \max_{x\in K}
    \left\{\ip{e_j}{D_x}-\frac{\Delta_x}{2}\right\}
    +\frac{r_t}{2}. \label{eqn:addsubtract}
\end{align}
Consequently,
\begin{align}
    \mathbb E_t r_t^{\text{RLS}}
    \leq {}&
    \eta\mathbb E_t\ip{g_t}{X_t}
    +\ip{x^\star}{e_j}\nonumber\\
    &+\max_{x\in K}
    \left\{\ip{e_j}{D_x}-\frac{\Delta_x}{2}\right\}
    +\frac12\mathbb E_t r_t.
    \label{eqn:staged-rls-bound}
\end{align}

Adding \eqref{eqn:staged-ts-bound} and \eqref{eqn:staged-rls-bound}, cancelling the terms involving $\ip{x^\star}{e_j}$, and using $\Delta_x\geq0$, we finally arrive at the following bound on the instantaneous regret:
\begin{align}
    \frac12\mathbb E_t r_t
    \leq {}&
    \eta\mathbb E_t\ip{g_t}{X_t}\nonumber\\
    &+\max_{x\in K}
    \left\{\ip{e_j}{D_x}-\frac{\Delta_x}{2}\right\}
    +\max_{x\in K}
    \left\{-\ip{e_j}{D_x}-\frac{\Delta_x}{2}\right\}\nonumber\\
    &-2\left[
    \mathbb E_t J\left(\ts+\frac{\eta}{2}g_t\right)-J(\ts)
    \right].
    \label{eqn:staged-combined}
\end{align}

\paragraph{Relating the estimation error to the Jensen gap.}
The form of \eqref{eqn:staged-combined} suggests introducing the functions

\boxit{\begin{equation}
    \Phi(u)\bydef\max_{x\in K}
    \left\{\ip{u}{D_x}-\frac{\Delta_x}{2}\right\},
    \qquad
    \Psi(u)\bydef\Phi(u)+\Phi(-u).
    \label{eqn:phi-psi}
\end{equation}
}
Both functions are nonnegative and convex, and $\Psi$ is even. The two maxima in \eqref{eqn:staged-combined} together constitute the function value $\Psi(e_j)$, which serves as a measure of the error in the sampling mean adapted to the geometry of the decision problem.

The key observation is that the very same function $\Phi$ also helps to lower-bound the favourable Jensen gap (final) term in \eqref{eqn:staged-combined}. Indeed, for any $u\in\R^d$,
\begin{align*}
    \Phi(u)
    &=\frac12\max_{x\in K}\ip{\ts+2u}{x-x^\star}\\
    &=\frac12\left[J(\ts+2u)-J(\ts)-2\ip{x^\star}{u}\right].
\end{align*}
Taking $u=(\eta/4)g_t$ and using $\mathbb E_t g_t=0$, we obtain
\[
    \mathbb E_t J\left(\ts+\frac{\eta}{2}g_t\right)-J(\ts)
    =2\mathbb E_t\Phi\left(\frac{\eta}{4}g_t\right).
\]
Consequently, the instantaneous regret bound \eqref{eqn:staged-combined} can be rewritten as
\boxit{\begin{equation}
    \frac12\mathbb E_t r_t
    \leq
    \eta\mathbb E_t\ip{g_t}{X_t}
    +\Psi(e_j)
    -4\mathbb E_t\Phi\left(\frac{\eta}{4}g_t\right).
    \label{eqn:staged-preliminary}
\end{equation}
}

\begin{remark}[A Fenchel conjugate interpretation]
The function $\Phi$ admits a natural interpretation in terms of
convex duality. Indeed, consider the translated action set
$\mathcal D=K-x^\star$ and define the extended-real-valued convex
function
\[
    F(z)\bydef -\frac12\ip{\ts}{z}+\iota_{\mathcal D}(z),
\]
where $\iota_{\mathcal D}$ denotes the convex indicator function
of $\mathcal D$, taking the value $0$ on $\mathcal D$ and
$+\infty$ elsewhere. Observe that $F(D_x)=\Delta_x/2$ for every
$x\in K$. The Fenchel conjugate of $F$ is precisely
\begin{align*}
    F^*(u)
    &=\sup_{z\in\R^d}\left\{\ip{u}{z}-F(z)\right\}\\
    &=\max_{x\in K}\left\{\ip{u}{D_x}-\frac{\Delta_x}{2}\right\}
    =\Phi(u).
\end{align*}
Thus, $\Phi$ is the Fenchel conjugate of the instantaneous regret
function scaled by one-half and expressed in coordinates centred
at the optimal action $x^\star$.

In particular, the key inequality \eqref{eqn:addsubtract} used above to control
$r_t^{\text{RLS}}$ is just the
Fenchel--Young inequality,
\[
    \ip{e_j}{D_{X_t}}
    \leq F(D_{X_t})+F^*(e_j)
    =\frac{r_t}{2}+\Phi(e_j).
\]
This provides a natural motivation for the introduction of $\Phi$.
Indeed, $\Phi$ is the pointwise smallest function for which
$\ip{u}{D_x}\leq\Delta_x/2+\Phi(u)$ holds simultaneously for
all $u\in\R^d$ and $x\in K$.
\end{remark}

This inequality suggests a natural strategy for controlling regret. By the conditional symmetry of $g_t$, the third term
in \eqref{eqn:staged-preliminary} equals
$-2\mathbb E_t\Psi((\eta/4)g_t)$. If the statistical error in the sampling mean (second term above), measured by $\Psi$, can be related to the expected value of the same function evaluated at a Gaussian perturbation (third term), then {\em the favourable third term in \eqref{eqn:staged-preliminary} can be used to compensate for the estimation error of the second term}. This is the essential principle underlying the separation of estimation and sampling across successive stages of StaGS.

\paragraph{Freezing the sampling mean in stages.}
Let $I_j$ denote the set of rounds in a completed stage $j$, and let
\[
    V_{j,\mathrm{end}}=I_d+\sum_{t\in I_j}X_tX_t^\top
\]
be its final precision matrix. The estimate constructed at the end of this stage satisfies
\begin{align*}
    e_{j+1}
    &=h_{j+1}-\ts =V_{j,\mathrm{end}}^{-1}
    \left(\sum_{t\in I_j}X_tW_t-\ts\right).
\end{align*}
We would like to compare the distribution of this estimation
error, conditional on the stage design, to that of a centred
Gaussian with covariance proportional to
$V_{j,\mathrm{end}}^{-1}$.
A difficulty with such a comparison in an adaptive bandit setting is that the design matrix itself may depend on the noise realizations appearing in the above expression. In particular, conditioning on the sequence of selected actions can destroy the conditional centredness and sub-Gaussianity of the reward noises.

This observation motivates freezing the sampling mean throughout each stage. Conditional on the history at the beginning of a stage, its entire sequence of actions is then determined by the fresh Gaussian draws alone. We may therefore condition on the stage design while retaining the conditional noise assumptions required for the statistical comparison.

Specifically, we establish that, for $\kappa=\max\{\sqrt{\pi/2},2\sigma\} = O(1+\sigma)$ and any even convex Lipschitz function $f:\R^d\to\R$,
\begin{equation}
    \mathbb E f(e_{j+1})
    \leq
    \mathbb E f\left(\kappa V_{j,\mathrm{end}}^{-1/2}G\right),
    \qquad G\sim\mathcal N(0,I_d),
    \label{eqn:staged-convex-comparison}
\end{equation}
where $G$ is independent of the stage history and design. The argument proceeds by replacing the scalar reward noises, successively in reverse chronological order, by independent centred Gaussian variables of variance $4\sigma^2$, using a conditional convex comparison inequality. The evenness of $f$ further allows us to incorporate the regularization bias into the comparison by symmetrization. The resulting Gaussian has covariance bounded above in the positive semidefinite order by
\[
    V_{j,\mathrm{end}}^{-1}
    \left(
    4\sigma^2\sum_{t\in I_j}X_tX_t^\top
    +\frac{\pi}{2}\ts \ts^\top
    \right)
    V_{j,\mathrm{end}}^{-1}
    \preceq \kappa^2 V_{j,\mathrm{end}}^{-1}.
\]

Applying \eqref{eqn:staged-convex-comparison} with $f=\Psi$ and exploiting Gaussian symmetry gives
\begin{align}
    \mathbb E\Psi(e_{j+1})
    &\leq\mathbb E\Psi\left(\kappa V_{j,\mathrm{end}}^{-1/2}G\right)\nonumber\\
    &=2\mathbb E\Phi\left(\kappa V_{j,\mathrm{end}}^{-1/2}G\right).
    \label{eqn:staged-estimation-preliminary}
\end{align}

\paragraph{The choice of exploration scale.}
Comparing \eqref{eqn:staged-estimation-preliminary} to the instantaneous regret bound \eqref{eqn:staged-preliminary} derived earlier, we see that the favourable contribution to the regret bound involves Gaussian perturbations at scale $\eta/4$, whereas the statistical comparison for the estimation error involves Gaussian perturbations at scale $\kappa$. This motivates the choice $\eta=4\kappa$. With this choice, introduce the Gaussian potential function
\[
    P(V)\bydef\mathbb E_G\Phi(\kappa V^{-1/2}G),
    \qquad G\sim\mathcal N(0,I_d),
\]
and write $\gamma_t\bydef\mathbb E_t\ip{g_t}{X_t}$. Our two principal inequalities now take the particularly convenient form

\boxit{\begin{align}
    \frac12\mathbb E_t r_t
    &\leq 4\kappa\gamma_t+\Psi(e_j)-4P(V_t),
    \label{eqn:staged-one-step}\\
    \mathbb E\Psi(e_{j+1})
    &\leq 2\mathbb E P(V_{j,\mathrm{end}}).
    \label{eqn:staged-estimation}
\end{align}
}

The same Gaussian potential that appears with a negative coefficient in the regret bound for the current stage thus appears with a positive coefficient in the upper bound on the estimation error for the next stage.

\paragraph{The role of doubling the stage lengths and the second cancellation.}
It remains to determine how long an estimate constructed at the end of a stage may be used in the subsequent stage. To this end, observe that $P(V)$ is nonincreasing in the positive semidefinite order. Indeed, if $V'\succeq V$, a centred Gaussian with covariance $\kappa^2V^{-1}$ can be obtained by adding an independent centred Gaussian to one with covariance $\kappa^2(V')^{-1}$. The claim follows from the convexity of $\Phi$ and Jensen's inequality.

Since the precision matrix increases monotonically within a stage, we have
\[
    P(V_t)\geq P(V_{j,\mathrm{end}})
    \qquad\text{for every }t\in I_j.
\]
Consequently, a completed stage of length $n_j$ contributes a favourable term of magnitude at least $4n_j\mathbb E P(V_{j,\mathrm{end}})$ to the cumulative regret bound. On the other hand, by \eqref{eqn:staged-estimation}, every subsequent use of the estimate $h_{j+1}$ incurs an expected estimation error contribution of at most $2\mathbb E P(V_{j,\mathrm{end}})$. The favourable contribution accumulated during stage $j$ therefore suffices to compensate for at most $2n_j$ such uses. This motivates the doubling schedule
\[
    \boxed{n_{j+1}=2n_j.}
\]

More formally, let $I_{j+1}$ denote the rounds of stage $j+1$ played up to the horizon $n$, allowing for the possibility that this stage is incomplete. Then
\begin{align}
    \sum_{t\in I_{j+1}}\mathbb E\Psi(e_{j+1})
    &\leq 2n_j\mathbb E\Psi(e_{j+1})\nonumber\\
    &\leq 4n_j\mathbb E P(V_{j,\mathrm{end}})\nonumber\\
    &\leq 4\sum_{t\in I_j}\mathbb E P(V_t).
    \label{eqn:staged-cancellation}
\end{align}
Summing \eqref{eqn:staged-one-step} over the first $n$ rounds and applying \eqref{eqn:staged-cancellation}, all estimation error contributions except that of the initial stage cancel against the favourable potential terms of the preceding stages. Since $h_0=0$ and
\[
    \Psi(-\ts)=\frac12\max_{x\in K}\Delta_x\leq1,
\]
we obtain

\boxit{
\begin{equation}
    \mathbb E R_n
    \leq 2\min\{d^2,n\}
    +8\kappa\sum_{t=1}^n\mathbb E\gamma_t.
    \label{eqn:staged-regret-reduction}
\end{equation}
}

There are thus two distinct cancellations underlying our regret analysis. The first occurs within each round, between the prediction errors along $x^\star$ in the two terms of the original Abeille--Lazaric decomposition \eqref{eqn:al-decomposition}. The second occurs across successive stages, between the statistical error of an estimate and the favourable contribution generated by optimizing the randomized objectives during the stage in which that estimate was constructed. Together, these cancellations reduce the problem of bounding regret to that of controlling the cumulative alignment between the Gaussian perturbations and the actions selected by the algorithm.

\paragraph{Putting everything together for a basic $\Otilde(d \sqrt{n})$ regret bound.}
A nearly order-optimal regret bound follows naturally from \eqref{eqn:staged-regret-reduction} via the elliptical potential lemma. Consider a stage containing $m$ rounds, indexed locally by $i=1,\ldots,m$. By applying Cauchy--Schwarz and the elliptical potential lemma in turn,
\begin{align*}
    \sum_{i=1}^m\mathbb E\gamma_i
    &\leq \sum_{i=1}^m
    \mathbb E\left[\norm{G_i}_2\norm{X_i}_{V_i^{-1}}\right]\\
    &\leq
    \left(\sum_{i=1}^m\mathbb E\norm{G_i}_2^2\right)^{1/2}
    \left(\sum_{i=1}^m\mathbb E\norm{X_i}_{V_i^{-1}}^2\right)^{1/2}\\
    &\leq d\sqrt{2m\log(1+m/d)}.
\end{align*}
Since the stage lengths increase geometrically, the sum of their square roots through round $n$ is $O(\sqrt n)$. Substituting into \eqref{eqn:staged-regret-reduction} and using $\min\{d^2,n\}\leq d\sqrt n$ yields
\begin{equation}
    \mathbb E R_n
    =O\left((1+\sigma)d\sqrt{n\log(e+n/d)}\right).
    \label{eqn:staged-elementary-regret}
\end{equation}

Note: This application of the elliptical potential lemma makes no specific use of the manner in which the actions $X_i$ are selected by the algorithm. We can in fact obtain a sharper bound without the additional polylog($n$) factor by exploiting the fact that, within each stage, these actions maximize Gaussian perturbations of a common, fixed linear objective. This is relegated to Appendix \ref{app:nologfactor}. 

\subsection{Randomizing the mean refresh times (RaGS)}

The doubling schedule of StaGS (Algorithm~\ref{alg:stagedgs})
is an instance of a more general principle governing the reuse
of statistical estimates. We show that the same cancellation of
estimation errors can be achieved by controlling the expected
number of uses of each candidate estimate as the sampling mean.
This leads naturally to a randomized update rule that refreshes
the sampling mean at the end of each round with a suitably
chosen time-dependent probability.

RaGS (Algorithm~\ref{alg:onlinegs}) refreshes the sampling mean
at the end of round $t$ with probability $p_t=2/(t+D)$, where
$D=d^2+1$. Upon a successful coin toss, the current regression
estimate becomes the new sampling mean. A further departure
from StaGS is that the accumulated regression statistics are
{\em discounted} rather than reinitialized, allowing a bounded
contribution from past observations to be retained.
For computational efficiency, we maintain a factor $L$ of the
inverse precision matrix $V^{-1}$, satisfying $LL^\top=V^{-1}$,
and implement both the regression and discounting updates
directly in terms of this factor.

\begin{algorithm}[htbp]
    \caption{{\bf Ra}ndomly-restarted {\bf G}aussian {\bf S}ampling for linear bandits (RaGS)}
    \label{alg:onlinegs}
    \begin{algorithmic}[1]
        \STATE {\bf Input:} Dimension $d$, action set $K\subset\R^d$, noise sub-Gaussianity parameter $\sigma\geq0$.
        \STATE {\bf Initialize:}
        $D=d^2+1$, $\kappa=\max\left\{3\sqrt{\pi/2},\,2\sigma\right\}$, $\eta=4\kappa$.
        \STATE Set sampling mean $h=0\in\R^d$, response vector $b=0\in\R^d$, and inverse precision factor $L=I_d$.
        \FOR{$t=1,2,\ldots$}
            \STATE Sample $G_t\sim\gaussian{0}{I_d}$ and set $\theta_t=h+\eta LG_t$.
            \STATE Play $X_t\in\argmax_{x\in K}\ip{x}{\theta_t}$ and observe $Y_t$.
            \STATE Set $u=L^\top X_t$ and $a=\sqrt{1+u^\top u}$.
            \STATE Update the regression
            \begin{align*}
                L &\gets L-\frac{(Lu)u^\top}{a(1+a)},\\
                b &\gets b+X_tY_t.
            \end{align*}
            \STATE Draw an independent Bernoulli coin with success probability $p_t=2/(t+D)$.
            \IF{the coin succeeds}
                \STATE Update the sampling mean $h\gets L(L^\top b)$.
                \STATE Discount the regression statistics
                \begin{align*}
                    L &\gets (3I_d+L)/4,\\
                    b &\gets b/(1+\norm{b}_2).
                \end{align*}
            \ENDIF
        \ENDFOR
    \end{algorithmic}
\end{algorithm}

The rank-one update to $L$ is a consequence of the Sherman-Morrison matrix inversion formula:
\[
    (I_d+uu^\top)^{-1}= I_d - \frac{uu^\top}{1+u^\top u} = \left(I_d-\frac{uu^\top}{a(1+a)}\right)^2
    ,
    \quad a=\sqrt{1+u^\top u}.
\]
If $LL^\top=V^{-1}$ before incorporating the observation, the updated factor satisfies
\[
   L_{\text{new}} L_{\text{new}}^\top =  L(I_d+uu^\top)^{-1}L^\top
    =(V+X_tX_t^\top)^{-1} = V_{\text{new}}^{-1},
\]
maintaining the invariant.

All the operations in Algorithm~\ref{alg:onlinegs}, apart from the linear optimization oracle call, can thus be implemented using matrix-vector products, outer products and elementary vector and matrix operations, requiring $O(d^2)$ arithmetic operations per round and $O(d^2)$ storage.

\begin{remark}[Alternative discounting rules]
For the regret analysis, the only requirements on the discounted
regression statistics $(\widetilde V,\widetilde b)$ are that
$I_d\preceq\widetilde V\preceq4I_d$ and $\norm{\widetilde b}_2\leq1$.
One could therefore maintain the precision matrix $V$ directly and,
upon a successful coin toss, after updating the sampling mean to
$h=V^{-1}b$, employ the simpler discounting rule
\[
    V\gets I_d+\frac{V-I_d}{1+\operatorname{tr}(V-I_d)},
    \qquad
    b\gets\frac{b}{1+\norm{b}_2}.
\]
However, recomputing a
square root factor of the discounted inverse precision matrix
for subsequent Gaussian sampling would typically require
$O(d^3)$ arithmetic operations at each restart. The factor-based
discounting rule in Algorithm~\ref{alg:onlinegs} avoids this
overhead and retains $O(d^2)$ computational effort per round.
\end{remark}

Similar to StaGS, RaGS enjoys the following regret guarantee:

\begin{restatable}[Expected regret of RaGS]{theorem}{raGSRegret}
\label{thm:onlinegs}
Under the assumptions of Section~\ref{sec:setting}, run RaGS
(Algorithm~\ref{alg:onlinegs}) with $D=d^2+1$, $p_t=2/(t+D)$,
$\kappa=\max\{3\sqrt{\pi/2},2\sigma\}$ and $\eta=4\kappa$.
There is a universal constant $C$ such that, for every integer
$n\geq1$, its expected pseudo-regret satisfies
\[
    \mathbb E_{\ts} R_n
    =\mathbb E_{\ts}\sum_{t=1}^n
      \bigl(J(\ts)-\ip{X_t}{\ts}\bigr)
    \leq C(1+\sigma)d\sqrt n .
\]
The expectation is over the Gaussian draws, the Bernoulli coins and
the reward noise.
\end{restatable}

The full proof is given in Appendix~\ref{app:onlinegs}.

\subsubsection{Deriving the randomized mean refresh rule}

The design of RaGS (Algorithm~\ref{alg:onlinegs}) is motivated by the following question: Can we reproduce the key cancellation of estimation errors across successive stages of StaGS (Algorithm~\ref{alg:stagedgs}) through a randomized mean refresh rule that allows the sampling mean to be updated at the end of any round? In particular, can the probability of updating the sampling mean be derived directly from the requirement that the favourable contribution to the instantaneous regret bound compensate for the accumulated estimation errors?

To address this question, we revisit the two principal inequalities \eqref{eqn:staged-one-step} and \eqref{eqn:staged-estimation} underlying the design of StaGS. We shall see that the cancellation achieved through geometrically increasing stage lengths admits an alternative formulation in terms of a time-dependent potential that can telescope over individual rounds.

\paragraph{Candidate estimate at every round.}
Write $h_t$, $L_t$ and $b_t$ for the state of the algorithm immediately preceding the sampling operation at round $t$, and let
\[
    V_t=(L_tL_t^\top)^{-1},
    \qquad e_t=h_t-\ts.
\]
Upon incorporating the observation at round $t$, but before tossing the Bernoulli coin, the algorithm has available a candidate estimate
\[
    M_t\bydef (V_t^+)^{-1}b_t^+,
    \qquad
    V_t^+=V_t+X_tX_t^\top,\qquad
    b_t^+=b_t+X_tY_t.
\]
Denote the estimation error of this candidate by $\widehat e_t=M_t-\ts$. For the moment, let us leave the probability $p_t$ of updating the sampling mean unspecified. The update rule for the sampling mean can then be written as
\[
    h_{t+1}=
    \begin{cases}
        M_t, & \text{with probability }p_t,\\
        h_t, & \text{with probability }1-p_t.
    \end{cases}
\]
We seek to determine $p_t$ by examining the evolution of the estimation error contribution to regret.

\paragraph{The two principal inequalities.}
Recall the instantaneous regret bound \eqref{eqn:staged-one-step}. Specifically, writing $g_t=L_tG_t$, $\gamma_t=\mathbb E_t\ip{g_t}{X_t}$ and
\[
    P(V)=\mathbb E_G\Phi(\kappa V^{-1/2}G),
    \qquad G\sim\mathcal N(0,I_d),
\]
with the value of $\kappa$ specified in Algorithm~\ref{alg:onlinegs}, we have
\begin{equation}
    \frac12\mathbb E_t r_t
    \leq 4\kappa\gamma_t+\Psi(e_t)-4P(V_t).
    \label{eqn:online-one-step}
\end{equation}

The candidate $M_t$ is defined after observing $Y_t$ and before
drawing $C_t$, whether or not a restart occurs. For its error
$\widehat e_t=M_t-\theta^\star$, we establish, analogous to the statistical comparison \eqref{eqn:staged-estimation} for the candidate estimate available at the end of each round,
\begin{equation}
    \mathbb E\Psi(\widehat e_t)
    \leq 2\mathbb E P(V_t^+)
    \leq 2\mathbb E P(V_t).
    \label{eqn:online-estimation}
\end{equation}
The second inequality follows from the monotonicity of $P$ and the fact that $V_t^+\succeq V_t$. We defer the justification of the first inequality momentarily, and first examine its implications for the choice of $p_t$.

\paragraph{The evolution of the estimation error.}
Since the Bernoulli coin is tossed independently of the history through the observation at round $t$, we have
\begin{align*}
    \mathbb E\Psi(e_{t+1})
    &=(1-p_t)\mathbb E\Psi(e_t)
    +p_t\mathbb E\Psi(\widehat e_t).
\end{align*}
Applying \eqref{eqn:online-estimation} gives
\begin{equation}
    \mathbb E\Psi(e_{t+1})
    \leq (1-p_t)\mathbb E\Psi(e_t)
    +2p_t\mathbb E P(V_t).
    \label{eqn:online-error-evolution}
\end{equation}
The key observation is that the Gaussian potential $P(V_t)$ appears with opposite signs in \eqref{eqn:online-one-step} and \eqref{eqn:online-error-evolution}, just as it did in the corresponding pair of inequalities for StaGS. We would like to exploit this observation to eliminate the cumulative estimation error contribution from the regret bound.

\paragraph{Deriving the restart probability through a time-dependent potential.}
In the staged algorithm, we achieved cancellation by controlling the number of subsequent rounds for which each estimate was used. Here, we seek a sequence of positive deterministic weights $(w_t)_{t\geq1}$ such that the time-dependent potential
\[
    \mathcal L_t\bydef w_t\mathbb E\Psi(e_t)
\]
satisfies a telescoping inequality of the form
\begin{equation}
    \frac12\mathbb E r_t
    \leq \text{const} \cdot \mathbb E\gamma_t
    +\mathcal L_t-\mathcal L_{t+1}.
    \label{eqn:online-desired-telescoping}
\end{equation}
Such an inequality would immediately reduce the cumulative regret analysis to bounding the exploration contribution $\sum_{t=1}^n\mathbb E\gamma_t$, up to the initial value of the potential.

To this end, let us multiply \eqref{eqn:online-error-evolution} by $w_{t+1}$ and add the resulting inequality to the unconditional expectation of \eqref{eqn:online-one-step}. This yields
\begin{align}
    \frac12\mathbb E r_t
    +w_{t+1}\mathbb E\Psi(e_{t+1})
    \leq {}&
    4\kappa\mathbb E\gamma_t\nonumber\\
    &+\left[1+w_{t+1}(1-p_t)\right]\mathbb E\Psi(e_t)
    \nonumber\\
    &+\left[2w_{t+1}p_t-4\right]\mathbb E P(V_t).
    \label{eqn:online-combined}
\end{align}
Comparing \eqref{eqn:online-combined} with the desired inequality \eqref{eqn:online-desired-telescoping}, we see that it suffices to choose the weights and the restart probabilities jointly so as to satisfy
\boxit{
\begin{align}
    1+w_{t+1}(1-p_t)&=w_t,
    \label{eqn:online-weight-condition}\\
    2w_{t+1}p_t-4&=0.
    \label{eqn:online-probability-condition}
\end{align}
}
The first condition ensures that the estimation error contributions telescope across consecutive rounds, while the second ensures that the Gaussian potential terms cancel exactly.

Substituting $w_{t+1}p_t=2$ from \eqref{eqn:online-probability-condition} into \eqref{eqn:online-weight-condition}, we obtain
\[
    w_{t+1}=w_t+1.
\]
Thus the weight assigned to the estimation error must grow linearly with time under these two conditions. Setting $w_1=D$ gives
\[
    w_t=t+D-1,
\]
and consequently
\boxit{
\begin{equation}
    p_t=\frac{2}{w_{t+1}}=\frac{2}{t+D}.
    \label{eqn:online-restart-probability}
\end{equation}
}
This recovers precisely the Bernoulli restart probability used in Algorithm~\ref{alg:onlinegs}. We take $D=d^2+1$, matching the initial time scale of the algorithm to approximately that of the first stage of StaGS.

With these choices, \eqref{eqn:online-combined} becomes
\begin{align}
    \frac12\mathbb E r_t
    +(t+D)\mathbb E\Psi(e_{t+1})
    \leq
    4\kappa\mathbb E\gamma_t
    +(t+D-1)\mathbb E\Psi(e_t).
    \label{eqn:online-telescoping}
\end{align}
Summing over $t=1,\ldots,n$, we obtain
\[
    \frac12\mathbb E R_n
    +(n+D)\mathbb E\Psi(e_{n+1})
    \leq
    4\kappa\sum_{t=1}^n\mathbb E\gamma_t
    +D\mathbb E\Psi(e_1).
\]
Since $h_1=0$, we have $\Psi(e_1)=\Psi(-\ts)\leq1$. Dropping the nonnegative terminal potential and combining the resulting bound with the trivial bound $R_n\leq2n$ gives
\boxit{
\begin{equation}
    \mathbb E R_n
    \leq 2\min\{D,n\}
    +8\kappa\sum_{t=1}^n\mathbb E\gamma_t.
    \label{eqn:online-regret-reduction}
\end{equation}
}
This is the counterpart, for RaGS, of the regret reduction \eqref{eqn:staged-regret-reduction} obtained for StaGS.

\paragraph{An interpretation of the restart probability.}
The choice of $p_t$ in \eqref{eqn:online-restart-probability} also admits a natural interpretation in terms of the expected number of rounds for which an estimate is used. Suppose that the coin succeeds at the end of round $t$, so that the candidate estimate $M_t$ becomes the new sampling mean. The probability that this estimate continues to serve as the sampling mean at round $s>t$ is
\begin{align*}
    \prod_{u=t+1}^{s-1}(1-p_u)
    &=\prod_{u=t+1}^{s-1}\frac{u+D-2}{u+D}\\
    &=\frac{(t+D-1)(t+D)}{(s+D-2)(s+D-1)}.
\end{align*}
Summing over $s>t$, the expected number of subsequent uses of $M_t$, conditional on its selection, is
\begin{align*}
    \sum_{s=t+1}^{\infty}\prod_{u=t+1}^{s-1}(1-p_u)
    &=(t+D-1)(t+D)
    \sum_{s=t+1}^{\infty}
    \left(\frac{1}{s+D-2}-\frac{1}{s+D-1}\right)\\
    &=t+D.
\end{align*}
Since the candidate is selected with probability $p_t=2/(t+D)$, its unconditional expected number of uses over an infinite run is exactly
\[
    \boxed{p_t(t+D)=2.}
\]
In view of \eqref{eqn:online-estimation}, the total expected estimation error contribution attributable to the candidate constructed at round $t$ is therefore at most $4\mathbb E P(V_t)$, precisely the magnitude of the favourable contribution in the instantaneous regret bound at that round.

There is a further correspondence with the doubling schedule of StaGS. Let $\tau_0=0$ and let $\tau_1,\tau_2,\ldots$ denote the successive rounds at which the Bernoulli coin succeeds. The preceding calculation gives
\[
    \mathbb E[\tau_{j+1}-\tau_j\mid\tau_j]
    =\tau_j+D,
\]
including the initial interval, whose expected length is $D$. It follows by induction that
\[
    \mathbb E\tau_j=(2^j-1)D,
    \qquad
    \mathbb E[\tau_{j+1}-\tau_j]=2^jD.
\]
Thus RaGS reproduces the geometrically doubling lengths of StaGS in expectation, even though no deterministic restriction is imposed on the lengths of successive intervals between restarts.

\paragraph{The $L, b$ Updates: Discounting the regression statistics.}
It remains to explain the choice of updates to $L$ and $b$ upon a successful coin toss, and to justify the statistical comparison \eqref{eqn:online-estimation}. Recall that StaGS reinitializes its regression at the beginning of each stage by setting $V=I_d$ and $b=0$. In RaGS, we allow the regression to retain a dependence on the observations preceding the most recent restart. The purpose of discounting is to ensure that the resulting contribution to the regularization bias remains uniformly bounded, so that the Gaussian comparison argument continues to apply.

Consider any interval between successive restarts and denote its initial precision matrix and response vector by $U$ and $b_0$, respectively. We claim that the discounting operations ensure
\begin{equation}
    I_d\preceq U\preceq4I_d,
    \qquad \norm{b_0}_2\leq1.
    \label{eqn:online-initial-state}
\end{equation}
These inequalities hold at initialization. Moreover, since each regression update increases the precision matrix in the positive semidefinite order, we have $\norm{L}_{\mathrm{op}}\leq1$ immediately before discounting. Consequently, for every $z\in\R^d$,
\[
    \frac12\norm{z}_2
    \leq\left\|\frac{3I_d+L}{4}z\right\|_2
    \leq\norm{z}_2.
\]
The singular values of the discounted factor therefore lie in $[1/2,1]$, which gives the first assertion in \eqref{eqn:online-initial-state}. The second follows immediately from the update $b\gets b/(1+\norm{b}_2)$.

Now consider the candidate estimate $M_t$ constructed at an arbitrary round $t$ in this interval. Writing $I(t)$ for the rounds since the most recent restart, up to and including round $t$, we have
\[
    V_t^+=U+\sum_{s\in I(t)}X_sX_s^\top,
\]
and
\begin{align}
    \widehat e_t
    =M_t-\ts
    =(V_t^+)^{-1}
    \left(
    \sum_{s\in I(t)}X_sW_s+b_0-U\ts
    \right).
    \label{eqn:online-candidate-error}
\end{align}
Relative to StaGS, the initial precision is now $U$ in place of
$I_d$, and the bias vector is $b_0-U\theta^\star$ in place of
$-\theta^\star$. By \eqref{eqn:online-initial-state},
\begin{align*}
    \norm{U^{-1/2}(b_0-U\ts)}_2
    &\leq\norm{U^{-1/2}b_0}_2+\norm{U^{1/2}\ts}_2\\
    &\leq1+2=3.
\end{align*}
Hence
\[
    (b_0-U\ts)(b_0-U\ts)^\top\preceq9U.
\]
Conditional on the history at the beginning of the interval and the intervening coin outcomes, the sampling mean remains frozen throughout the interval. Since the coins are generated independently, the same conditional design argument used for StaGS applies, with past coin outcomes included in the history for the conditional noise assumption. Repeating the convex comparison argument with the modified bias vector in \eqref{eqn:online-candidate-error}, the covariance of the resulting centred Gaussian is bounded above by
\[
    (V_t^+)^{-1}
    \left(
    4\sigma^2\sum_{s\in I(t)}X_sX_s^\top
    +\frac{9\pi}{2}U
    \right)
    (V_t^+)^{-1}
    \preceq\kappa^2(V_t^+)^{-1},
\]
provided that
\[
    \kappa=\max\left\{3\sqrt{\pi/2},\,2\sigma\right\}.
\]
This explains the slightly larger exploration scale used by RaGS. Applying the comparison with $f=\Psi$ and averaging over the conditioning establishes \eqref{eqn:online-estimation}.

\paragraph{Controlling the cumulative exploration contribution.}
In view of \eqref{eqn:online-regret-reduction}, it remains to control the sum $\sum_{t=1}^n\mathbb E\gamma_t$ associated with randomized exploration. The main difference from the corresponding analysis of StaGS is that the intervals over which the sampling mean remains frozen now have {\em random} lengths. The proof establishes that the choice of restart probabilities also ensures that the sum of the square roots of these lengths is $O(\sqrt n)$ in expectation. 

Let $m_1,\ldots,m_N$ be the lengths of the intervals through
round $n$. Conditioning on the coin schedule and the history
at the start of each interval, Lemma~\ref{lem:gs-exploration} (from the appendix)
bounds its expected exploration contribution by
$C_0d\sqrt{m_j}$. Averaging and applying
Lemma~\ref{lem:gs-lengths} gives
\[
    \sum_{t=1}^n\mathbb E\gamma_t
    \leq C_0d\,\mathbb E\sum_{j=1}^N\sqrt{m_j}
    \leq 5C_0d\sqrt n .
\]
Substituting into \eqref{eqn:online-regret-reduction} and using
$\min\{D,n\}\leq\sqrt{Dn}\leq\sqrt{2}\,d\sqrt n$ proves
Theorem~\ref{thm:onlinegs}.

\section{Discussion and Concluding Remarks}
Our results show that minimax-optimal regret for linear bandits is
attainable by computationally efficient posterior sampling algorithms.
Several interesting questions remain open. First, can
ordinary Thompson sampling, without posterior variance inflation,
achieve $\widetilde{O}(d\sqrt{n})$ expected frequentist regret for
arbitrary fixed action sets, dispensing with the geometric assumptions
of \citet{abeille2025when}? Second, how sharply does the regret of our
algorithms concentrate around its expectation? In particular, can one
obtain near-optimal high-probability regret guarantees without tuning
the algorithms to the confidence level? Finally, can our results be
extended to contextual linear bandits with time-varying action sets
while retaining the computational simplicity of a single linear
optimization oracle call per round?

\subsection{AI Usage}
AI tools, including ChatGPT (OpenAI) and Claude (Anthropic) were used in designing the algorithms, carrying out performance analyses, locating references, making illustrations and drafting the manuscript. The author takes full responsibility for its contents.

\clearpage
\appendix

\begin{center}
    {\LARGE\bfseries Appendix}
\end{center}

\section{Proof of Theorem~\ref{thm:stagedgs} (StaGS regret bound)}
\label{app:stagedgs}

\staGSRegret*

We first establish three key ingredients used by both algorithms: (i) An instantaneous regret bound with a negative term that can be used to cancel off errors in the mean of the randomized sampler, (ii) A Gaussian comparison inequality that bounds the error of a regression estimate formed while that mean is fixed, (iii) A bound on the the cumulative exploration contribution on any such interval. The last ingredient helps to remove the usual logarithmic $\log(n)$ factor picked up from the elementary elliptical potential-based bound, via a potential-based bounding technique.

\subsection{Instantaneous regret bound}

Fix $x^\star\in\arg\max_{x\in K}\ip{x}{\ts}$. For $x\in K$, set
$D_x=x-x^\star$ and $\Delta_x=-\ip{D_x}{\ts}\in[0,2]$. Thus
$r_t=\Delta_{X_t}$. Recall the functions
\begin{align*}
    \Phi(u)&=\max_{x\in K}
       \left\{\ip{u}{D_x}-\frac{\Delta_x}{2}\right\},
    &\Psi(u)&=\Phi(u)+\Phi(-u),\\
    P(V)&=\mathbb E_G\Phi(\kappa V^{-1/2}G),
    &G&\sim\mathcal N(0,I_d).
\end{align*}
The choice $x=x^\star$ shows that $\Phi\geq 0$. Since $\norm{D_x}_2\leq 2$,
$\Phi$ is convex and $2$-Lipschitz. In particular, $\Psi$ is even,
convex and Lipschitz. We will use the identities
\begin{equation}
    \mathbb E_G\Psi(\kappa V^{-1/2}G)=2P(V),
    \qquad
    \Psi(-\ts)=\frac12\max_{x\in K}\Delta_x\leq 1 .
    \label{eq:gs-symmetry}
\end{equation}
The first follows from symmetry and the second from
$\ip{\ts}{D_x}=-\Delta_x$.

For $V'\succeq V\succ 0$, we have $P(V')\leq P(V)$. This is because $(V')^{-1}\preceq V^{-1}$, and adding an independent centred Gaussian
of covariance $\kappa^2(V^{-1}-(V')^{-1})$ to a Gaussian of covariance
$\kappa^2(V')^{-1}$ can only increase the expectation of a convex
function, by the conditional form of Jensen's inequality.

Let $\mathbb E_t$ denote expectation given the starting history of
round $t$, consisting of the preceding actions and rewards (and all preceding coins in case of the RaGS algorithm). Note that this does not record the Gaussian draws that drive the random sampling but nevertheless determines the algorithm's state. Let $h$ and $V_t$ be the current
sampling mean and precision, $e=h-\ts$ and
$\theta_t=h+4\kappa g_t$, where $g_t$ is conditionally
$\mathcal N(0,V_t^{-1})$. Put $\gamma_t=\mathbb E_t\ip{g_t}{X_t}$.
We claim that
\begin{equation}
    \frac12\mathbb E_t r_t
    \leq 4\kappa\gamma_t+\Psi(e)-4P(V_t).
    \label{eq:gs-one-round}
\end{equation}

To see this, set $A(u)=J(u)-\ip{x^\star}{u}$. Optimality of $X_t$
for $\theta_t$ gives $A(\theta_t)=\ip{D_{X_t}}{\theta_t}$, so
\[
    r_t=4\kappa\ip{g_t}{D_{X_t}}+\ip{e}{D_{X_t}}-A(\theta_t).
\]
The midpoint of $\theta_t$ and $\ts-e$ is $\ts+2\kappa g_t$.
By convexity and the identity $A(\ts+2u)=2\Phi(u)$,
\[
    A(\theta_t)\geq 2A(\ts+2\kappa g_t)-A(\ts-e)
    \geq 4\Phi(\kappa g_t)-\Phi(-e),
\]
where the last inequality uses
$A(\ts-e)=\max_{x\in K}\{-\ip{e}{D_x}-\Delta_x\}\leq\Phi(-e)$.
Also $\ip{e}{D_{X_t}}\leq\Phi(e)+r_t/2$. Substituting these two
bounds and using $\mathbb E_t g_t=0$ proves \eqref{eq:gs-one-round}.

\subsection{A Gaussian comparison inequality and regression estimate error control}

Let $\mathcal H_t$ be the starting history of round $t$ together with the  current action $X_t$.
The noise assumption means that
\[
    \mathbb E[W_t\mid\mathcal H_t]=0,\qquad
    \mathbb E[\exp(\lambda W_t)\mid\mathcal H_t]
        \leq \exp(\lambda^2\sigma^2/2)
        \quad\text{for every }\lambda\in\R .
\]

The following tool effectively helps us transfer from conditionally sub-Gaussian noise in the observed rewards to a much simpler iid Gaussian noise model, at the expense of a small constant-factor blowup.

\begin{lemma}[Scalar convex comparison]
\label{lem:gs-scalar}
If $W$ is centred and $\sigma$-sub-Gaussian and
$Z\sim\mathcal N(0,1)$, then
$\mathbb E f(W)\leq\mathbb E f(2\sigma Z)$ for every convex
Lipschitz function $f:\R\to\R$.
\end{lemma}

\begin{proof}
The moment generating function bound gives $\mathbb E W^2\leq\sigma^2$
by comparing $1+\lambda^2\mathbb E W^2/2$ with
$\mathbb E\cosh(\lambda W)\leq\exp(\lambda^2\sigma^2/2)$ as
$\lambda\to 0$. This resolve the case $\sigma=0$. Otherwise let $U=W/\sigma$.

We first compare the expectations of $(u-a)_+=\max\{u-a,0\}$.
For $0\leq a\leq 1$, Cauchy--Schwarz and symmetry give
\[
    \mathbb E|U-a|\leq\sqrt{1+a^2}\leq\sqrt 2
    \leq 2\sqrt{2/\pi}=\mathbb E|2Z|\leq\mathbb E|2Z-a|.
\]
The last inequality holds since $a\mapsto\mathbb E|2Z-a|$ is even
and convex. Using $2y_+=|y|+y$ and equality of the means yields
$\mathbb E(U-a)_+\leq\mathbb E(2Z-a)_+$.
For $a\geq 1$, use $y_+\leq \exp(ay-1)/a$. With $\varphi$ denoting the
standard Gaussian density,
\[
    \mathbb E(U-a)_+
    \leq\frac{\exp(-a^2/2)}{\mathrm e a}
    \leq\varphi(a)
    =\mathbb E[Z\mathbf 1_{\{Z\geq a\}}]
    \leq\mathbb E(2Z-a)_+.
\]
For $a<0$, apply the positive-threshold bound to $-U$ and use
$(U-a)_+=U-a+(a-U)_+$.

Suppose $f$ is a convex, piecewise linear function with finitely many breakpoints $a_1<\cdots<a_k$, and let
$s_0,\ldots,s_k$ denote the slopes of its successive linear
pieces, ordered from left to right. By convexity,
$s_0\leq s_1\leq\cdots\leq s_k$. We may therefore write
\[
    f(u)=c+s_0u+\sum_{i=1}^k
    (s_i-s_{i-1})(u-a_i)_+,
\]
for some constant $c\in\R$, where each coefficient
$s_i-s_{i-1}$ is nonnegative. Since $U$ and $2Z$ have the
same mean, the affine term has the same expectation under
both distributions. Applying the preceding comparison to
each positive-part term and summing thus yields
\[
    \mathbb E f(U)\leq\mathbb E f(2Z).
\]

The inequality therefore holds for such functions. 

For the general case, one can interpolate
a convex Lipschitz function on grids of step size $1/k$ on $[-k,k]$ and
extend the two outermost segments linearly. The interpolants converge
pointwise and are bounded in absolute value by $|f(0)|+L|u|$ for
a common Lipschitz constant $L$. Dominated convergence and rescaling
then prove the claim.
\end{proof}

\begin{lemma}[Control of estimation error under fixed sampling mean]
\label{lem:gs-estimation}
Consider $m$ consecutive rounds with a fixed sampling mean, initial
precision $U\succ 0$ and initial response vector $b_0$. Let
\[
    V=U+\sum_{i=1}^m X_iX_i^\top,\qquad
    M=V^{-1}\left(b_0+\sum_{i=1}^m X_iY_i\right),\qquad
    \beta=b_0-U\ts,
\]
where the time indices $i$ are local. Suppose that $U,b_0$ are fixed by the starting history and that,
given this history, each action is chosen using
only the preceding actions in the interval and fresh Gaussian draws.
(For RaGS, the interval may be specified by an schedule determined by tossing coins, in
which case we condition on that schedule as well.)
Let $\mathcal D$ record the starting history, the schedule if present,
and $X_1,\ldots,X_m$. If $\norm{U^{-1/2}\beta}_2\leq B$ and
$\kappa\geq\max\{B\sqrt{\pi/2},2\sigma\}$, then for every even convex
Lipschitz function $f:\R^d\to\R$, we have
\begin{equation}
    \mathbb E[f(M-\ts)\mid\mathcal D]
    \leq \mathbb E_G f(\kappa V^{-1/2}G),
    \quad \text{with } G\sim\mathcal N(0,I_d)
    \ \text{independent of }\mathcal D .
    \label{eq:gs-estimation}
\end{equation}
In particular, $\mathbb E[\Psi(M-\ts)\mid\mathcal D]\leq 2P(V)$.
\end{lemma}

\begin{proof}
Condition on the starting history and, for RaGS, on the relevant
coin schedule. In the factorization of the joint law across time,
each prescribed coin outcome contributes a deterministic factor
$p_t$ or $1-p_t$. These factors cancel on conditioning, leaving the
action and reward kernels evaluated at the prescribed past outcomes.

Write $Q_i$ for the conditional law of $X_i$ and $\nu_i$ for that
of $W_i$. Since the sampling mean is fixed and the action rule
ignores rewards from this interval, $Q_i$ depends on $x_{<i}$ alone
once the initial information is fixed. Thus the alternating action
and noise kernels factor as
\[
  \left(\prod_{i=1}^m Q_i(\mathrm dx_i\mid x_{<i})\right)
  \left(\prod_{i=1}^m
    \nu_i(\mathrm dw_i\mid x_{\leq i},w_{<i})\right).
\]
For each fixed design the second product integrates to one, so the
first product is the marginal law of the design. The second product
therefore gives the conditional law of the noises for almost every
design. With $\mathcal A_i=\mathcal D\vee\sigma(W_1,\ldots,W_{i-1})$,
the conditional law of $W_i$ remains $\nu_i$. Thus, we have, almost surely,
\[
  \mathbb E[W_i\mid\mathcal A_i]=0,\qquad
  \mathbb E[\exp(\lambda W_i)\mid\mathcal A_i]
  \leq\exp(\lambda^2\sigma^2/2)\qquad(\lambda\in\mathbb R).
\]
This argument applies to every fixed prefix of the interval.

Now fix the design $X_i=x_i$. The regression error is
\[
    M-\ts=V^{-1}\left(\beta+\sum_{i=1}^m x_i W_i\right).
\]
Let $Z_0,Z_1,\ldots,Z_m$ be independent standard Gaussian random variables. Apply Lemma~\ref{lem:gs-scalar}
conditionally to $W_m$, keeping the preceding noises fixed. After
averaging over its equivalent iid Gaussian replacement $2\sigma Z_m$, the resulting function of
$W_{m-1}$ remains convex and Lipschitz. Repeating this procedure backwards yields
\[
    \mathbb E[f(M-\ts)\mid\mathcal D]
    \leq\mathbb E_Z f(S+V^{-1}\beta),
    \qquad S=2\sigma V^{-1}\sum_{i=1}^m x_iZ_i .
\]

The symmetry of $S$ and the evenness of $f$ imply that multiplying
$\beta$ by the independent fair sign $\operatorname{sign}(Z_0)$
leaves the right-hand expectation unchanged. Since
$\mathbb E[\sqrt{\pi/2}\,Z_0\mid\operatorname{sign}(Z_0)]
=\operatorname{sign}(Z_0)$, the conditional form of Jensen's inequality gives
\[
    \mathbb E_Z f(S+V^{-1}\beta)
    \leq\mathbb E_Z f\bigl(S+\sqrt{\pi/2}\,V^{-1}\beta Z_0\bigr).
\]
The argument of $f$ on the right is a centred Gaussian.
As $\beta\beta^\top\preceq B^2U$, its covariance satisfies
\[
    V^{-1}\left(4\sigma^2\sum_{i=1}^m x_ix_i^\top
                      +\frac{\pi}{2}\beta\beta^\top\right)V^{-1}
    \preceq \kappa^2 V^{-1}\left(\sum_{i=1}^m x_ix_i^\top+U\right)V^{-1}
    =\kappa^2 V^{-1}.
\]
Adding an independent centred Gaussian with the remaining covariance
and applying Jensen proves \eqref{eq:gs-estimation}. The subsequent assertion $\mathbb E[\Psi(M-\ts)\mid\mathcal D]\leq 2P(V)$
follows from \eqref{eq:gs-symmetry}.
\end{proof}

\subsection{How much a rank-1 update decreases the expected support value}

Towards removing the log($n$) dependence in the exploration bound, from applying the elliptical potential lemma, we will justify the following observation: the action determining the
next round's precision matrix maximises the very same random objective whose
expected value we track. 

\begin{lemma}[Decrease under a Gaussian rank-one update]
\label{lem:gs-decrease}
Let $f:\R^d\to\R$ be convex and $1$-Lipschitz, and let
$v(z)\in\partial f(z)$ be a measurable selection. For independent
$G,\widetilde G\sim\mathcal N(0,I_d)$, put
\[
    u=v(\widetilde G),\qquad
    \gamma=\mathbb E\ip{G}{v(G)},\qquad
    T_s(u)=(I_d+suu^\top)^{-1/2}\quad(0\leq s\leq 1).
\]
Then $\gamma\geq 0$ and
\begin{equation}
    \mathcal D_f
    :=\mathbb E\bigl[f(G)-f(T_1(u)G)\bigr]
    \geq \frac{\gamma^3}{80d^2}.
    \label{eq:gs-cubic}
\end{equation}
\end{lemma}

\begin{proof}
The subgradient inequality at $G$ and Jensen's inequality give
$\gamma\geq\mathbb E f(G)-f(0)\geq 0$. Also $\mathcal D_f\geq 0$
by Gaussian covariance comparison conditional on $u$. We may therefore
assume $\gamma>0$. We first prove the result for smooth $f$ with
bounded Hessian $H(z)=\nabla^2 f(z)\succeq 0$, so $v=\nabla f$.
Write
\[
    M=\mathbb E[v(G)v(G)^\top]=\mathbb E[uu^\top],
    \qquad S=\mathbb E H(G).
\]
Gaussian integration by parts gives
$S=\mathbb E[v(G)G^\top]$ and $\operatorname{tr}S=\gamma$.
Here and below we use
$\mathbb E[(w^\top G)\,q(G)]=\mathbb E[w^\top\nabla q(G)]$
for a fixed $w$, which follows by integrating against the Gaussian
density. The functions to which we apply this identity and their first
derivatives have at most polynomial growth.

\medskip
\noindent\emph{Step 1. The decrease in a fixed direction.}
Condition on $u$ and set $r=\norm{u}_2^2\leq 1$.
The map $T_s=T_s(u)$ is the identity on $u^\perp$ and scales $u$
by $(1+sr)^{-1/2}$. Thus $T_s'=-uu^\top/[2(1+sr)^{3/2}]$.
Differentiating under the expectation and integrating by parts gives
\begin{align*}
   -\frac{\mathrm d}{\mathrm ds}\mathbb E_G f(T_sG)
   &=\frac{\mathbb E_G[(u^\top G)\,u^\top v(T_sG)]}
           {2(1+sr)^{3/2}}\\
   &=\frac{\mathbb E_G[u^\top H(T_sG)u]}{2(1+sr)^2}.
\end{align*}
The differentiation is justified by $\norm{v(z)}_2\leq 1$ for all $z$
and the integrability of $\norm{G}_2$. The density of $T_sG$
relative to the standard Gaussian density at $z$ is
$(1+sr)^{1/2}\exp(-s(u^\top z)^2/2)$. Hence
\[
   \mathcal D_f
   =\mathbb E\left[
       u^\top H(G)u
       \int_0^1\frac{\exp(-s(u^\top G)^2/2)}{2(1+sr)^{3/2}}
       \,\mathrm ds\right].
\]
For $a\geq 0$, $\int_0^1\exp(-sa)\,\mathrm ds\geq 1/(1+a)$,
by $\exp(a)\geq 1+a$. Since $r\leq 1$ and $H(G)\succeq 0$,
\begin{equation}
    \mathbb E\frac{u^\top H(G)u}{1+(u^\top G)^2}
    \leq 2^{5/2}\mathcal D_f .
    \label{eq:gs-weighted-decrease}
\end{equation}

\medskip
\noindent\emph{Step 2. Recovering the trace of $S$.}
Our goal is to relate the directional quantity in
\eqref{eq:gs-weighted-decrease} to $\gamma=\operatorname{tr}S$.
Multiplying $u$ by an inverse of its second moment matrix would
recover the trace in expectation if $M$ were invertible. We regularize
this inverse to control directions in which $u$ has small second moment.
Let
\[
    \lambda=(\gamma/d)^2,\qquad B=(M+\lambda I_d)^{-1},\qquad w=Bu .
\]
By independence of $u$ and $G$,
\[
    \mathbb E[u^\top H(G)w]=\operatorname{tr}(SBM).
\]
In an orthonormal eigenbasis of $M$ with eigenvalues $\mu_k$,
$0\leq S_{kk}=\mathbb E[v_k(G)G_k]\leq\sqrt{\mu_k}$ by
Cauchy--Schwarz. Therefore
\begin{align*}
    \gamma-\operatorname{tr}(SBM)
    &=\sum_{k=1}^d\frac{\lambda S_{kk}}{\mu_k+\lambda}
      \leq \sum_{k=1}^d\frac{\lambda\sqrt{\mu_k}}{\mu_k+\lambda}
      \leq\frac{d\sqrt\lambda}{2}=\frac{\gamma}{2}.
\end{align*}
With $Q=1+(u^\top G)^2$, apply Cauchy--Schwarz to
$H(G)^{1/2}u/\sqrt Q$ and $\sqrt Q\,H(G)^{1/2}w$. We obtain
\begin{equation}
    \frac{\gamma^2}{4}
    \leq\left(\mathbb E[u^\top H(G)w]\right)^2
    \leq 2^{5/2}\mathcal D_f\,\mathbb E[Q\,w^\top H(G)w].
    \label{eq:gs-weighted-cs}
\end{equation}

\medskip
\noindent\emph{Step 3. Bounding the second factor.}
For fixed $u$ and $w=Bu$, integrate by parts once more, this time
differentiating $Q\,w^\top v(G)$ in the direction $w$. This gives
\begin{align*}
    \mathbb E_G[Q\,w^\top H(G)w]
     &=\mathbb E_G\left[(w^\top v(G))
       \bigl(Q\,w^\top G-2(w^\top u)(u^\top G)\bigr)\right]\\
     &\leq 7\norm{w}_2\sqrt{w^\top M w}.
\end{align*}
Indeed, the first factor inside the expectation has second moment
$w^\top M w$. For the second, the triangle inequality in $L^2$ and
H\"older's inequality give
\[
    \bigl\|(u^\top G)^2(w^\top G)\bigr\|_{L^2}
    \leq\bigl\|u^\top G\bigr\|_{L^6}^2
         \bigl\|w^\top G\bigr\|_{L^6}
    \leq\sqrt{15}\,\norm{w}_2 .
\]
Here we used $\norm{u}_2\leq 1$ and the sixth moment $15$ of a standard
Gaussian scalar. The other two terms have $L^2$ norms at most
$\norm{w}_2$ and $2\norm{w}_2$, respectively, and $3+\sqrt{15}<7$.
Averaging over $u$ and applying Cauchy--Schwarz yields
\begin{align*}
    \mathbb E[Q\,w^\top H(G)w]
    &\leq 7\sqrt{\operatorname{tr}(B^2M)
                      \operatorname{tr}((BM)^2)}
      \leq \frac{7d}{2\sqrt\lambda}
      = \frac{7d^2}{2\gamma},
\end{align*}
since $\mu_k/(\mu_k+\lambda)^2\leq 1/(4\lambda)$ and
$\mu_k/(\mu_k+\lambda)\leq 1$. Substitution in
\eqref{eq:gs-weighted-cs} proves \eqref{eq:gs-cubic}, as
$14\cdot 2^{5/2}<80$.

\medskip
\noindent\emph{Step 4. Removing the smoothness assumption.}
Let $f_\varepsilon$ be the convolution of $f$ with a smooth probability
density $\rho_\varepsilon$ supported on the ball of radius $\varepsilon$.
It is smooth, convex and $1$-Lipschitz, and
$\sup_z|f_\varepsilon(z)-f(z)|\leq\varepsilon$. Its Hessian is bounded
for each $\varepsilon>0$ since $\int\partial_{ij}\rho_\varepsilon=0$
and thus
\[
   |\partial_{ij} f_\varepsilon(z)|
   \leq \int_{\R^d}\norm{y}_2
             |\partial_{ij}\rho_\varepsilon(y)|\,\mathrm dy .
\]
At every differentiability point $z$ of $f$,
$\nabla f_\varepsilon(z)\to v(z)$. Indeed, the gradients are bounded
and, by passing to the limit in the subgradient inequality, any
subsequential limit belongs to the singleton $\partial f(z)$.
A Lipschitz function is differentiable almost everywhere by
Rademacher's theorem \citep{evans2015measure}. Hence the convergence holds almost surely at
both $G$ and $\widetilde G$.

Let us apply the smooth result with $u_\varepsilon=\nabla
f_\varepsilon(\widetilde G)$. Continuity gives
$T_1(u_\varepsilon)G\to T_1(u)G$ almost surely. The absolute values of
the two random variables defining the decrease and the alignment are
bounded by $2\norm{G}_2$ and $\norm{G}_2$, respectively, by the
Lipschitz bound and $\norm{T_1(u_\varepsilon)}_{\mathrm{op}}\leq 1$.
The lemma is now proven using the dominated convergence theorem as $\epsilon \to 0$.
\end{proof}

\subsection{Avoiding the elliptical-potential sum without incurring a $\log(n)$ factor}
\label{app:nologfactor}

\begin{lemma}[Gaussian exploration on a fixed interval]
\label{lem:gs-exploration}
Let $m\geq 1$, $V_1=U\succeq I_d$, $h\in\R^d$ and $\eta>0$.
For $i=1,\ldots,m$, draw $g_i$ conditionally from
$\mathcal N(0,V_i^{-1})$, choose an action $X_i$ maximising
$\ip{h+\eta g_i}{x}$ over $x\in K$, and set
$V_{i+1}=V_i+X_iX_i^\top$. With $\gamma_i=\mathbb E_i\ip{g_i}{X_i}$,
\begin{equation}
    \gamma_i\geq 0,\qquad
    \sum_{i=1}^m\mathbb E\gamma_i\leq C_0d\sqrt m
    \label{eq:gs-exploration}
\end{equation}
for a universal constant $C_0$. The bound is uniform in $h$, $U$ and
$\eta$, so it also holds conditionally when these
quantities are fixed by the conditioned-upon history.
\end{lemma}

\begin{proof}
Write $a=h/\eta$ and let $x(z)$ be the oracle output at $z$. For
$V\succeq I_d$ and $L=V^{-1/2}$, define
\[
    f_V(z)=J(a+Lz)-J(a),\qquad
    v_V(z)=Lx(a+Lz),\qquad
    F(V)=\mathbb E_G f_V(G).
\]
The function $f_V$ is convex and $1$-Lipschitz, as
$\norm{L}_{\mathrm{op}}\leq 1$ and $K$ lies in the unit ball.
Optimality at $a+Lz$ implies $v_V(z)\in\partial f_V(z)$.
Since $f_V(0)=0$, Jensen and the subgradient inequality imply
\[
    0\leq F(V_i)\leq\mathbb E_G\ip{G}{v_{V_i}(G)}=\gamma_i .
\]
In the last equality the Gaussian represents the current draw.
Multiplying the objective by $\eta>0$ preserves the set of maximisers.
At almost every Gaussian draw the maximiser is unique, since $J$
is differentiable almost everywhere and the draw is nonsingular.

Now condition on the history preceding draw $i$ and write $V=V_i$.
Represent the actual action by $X_i=x(a+L\widetilde G)$ and put
$u=LX_i=v_V(\widetilde G)$. The inverse precision after the update is
\[
    (V+X_iX_i^\top)^{-1}=L(I_d+uu^\top)^{-1}L.
\]
Thus, given $X_i$, a fresh perturbation with this covariance has the
law of $LT_1(u)G$ for a standard Gaussian $G$ independent of
$\widetilde G$. The same $a$ occurs in the objectives before and
after the update because the mean stays fixed. We therefore have
\begin{align*}
    F(V_i)-\mathbb E_i F(V_{i+1})
    &=\mathbb E_{G,\widetilde G}
       \bigl[f_V(G)-f_V(T_1(u)G)\bigr]
      \geq \frac{\gamma_i^3}{80d^2}
\end{align*}
by Lemma~\ref{lem:gs-decrease}. The expression $F(V_{m+1})$ uses the
same $a$ even if the algorithm changes its mean after round $m$.

Put $D_i=\mathbb E F(V_i)$ and $y_i=\mathbb E\gamma_i$. Averaging
and applying Jensen gives
\begin{equation}
    0\leq D_i\leq y_i,\qquad
    D_i-D_{i+1}\geq \frac{y_i^3}{80d^2}.
    \label{eq:gs-drop-sequence}
\end{equation}
This shows that the sequence $D_i$ is nonincreasing; we need no monotonicity of $y_i$.

Fix a threshold $\delta>0$. If $y_i\geq\delta$, then
$y_i^3\geq y_i\max\{\delta,D_i\}^2$. If $y_i<\delta$, we simply
bound it by $\delta$. In either case
\[
    y_i\leq\delta+
    80d^2\frac{D_i-D_{i+1}}{\max\{\delta,D_i\}^2}.
\]
Since $s\mapsto 1/\max\{\delta,s\}^2$ is nonincreasing, the sum of
the fractions is bounded by an integral over disjoint intervals,
\[
    \sum_{i=1}^m\frac{D_i-D_{i+1}}{\max\{\delta,D_i\}^2}
    \leq\sum_{i=1}^m
           \int_{D_{i+1}}^{D_i}\frac{\mathrm ds}{\max\{\delta,s\}^2}
    \leq\int_0^\infty\frac{\mathrm ds}{\max\{\delta,s\}^2}
    =\frac{2}{\delta}.
\]
Consequently $\sum_{i=1}^m y_i\leq m\delta+160d^2/\delta$.
Choosing $\delta=\sqrt{160}\,d/\sqrt m$ proves
\eqref{eq:gs-exploration} with $C_0=8\sqrt{10}$.
\end{proof}

\subsection{Cancellation across stages and completion of the proof}

\begin{proof}[Proof of Theorem~\ref{thm:stagedgs}]
Fix $n\geq 1$. Let $I_j$ be the rounds of stage $j$ played through
round $n$, let $m_j=|I_j|$, and let $\ell$ be the last stage reached.
Write $e_j=h_j-\ts$. For $j<\ell$, stage $j$ is complete and
$m_{j+1}\leq 2m_j$. Its final precision and next mean are
\[
    V_{j,\mathrm{end}}=I_d+\sum_{t\in I_j}X_tX_t^\top,\qquad
    h_{j+1}=V_{j,\mathrm{end}}^{-1}\sum_{t\in I_j}X_tY_t .
\]
The response vector is unused for choosing actions within the stage,
so Lemma~\ref{lem:gs-estimation} applies with $U=I_d$, $b_0=0$ and
$B=1$, since $\norm{\ts}_2\leq 1$. With the stated $\kappa$, this gives
$\mathbb E\Psi(e_{j+1})\leq 2\mathbb E P(V_{j,\mathrm{end}})$.
As $V_t\preceq V_{j,\mathrm{end}}$ throughout stage $j$,
\begin{equation}
    m_{j+1}\mathbb E\Psi(e_{j+1})
    \leq 4m_j\mathbb E P(V_{j,\mathrm{end}})
    \leq 4\sum_{t\in I_j}\mathbb E P(V_t).
    \label{eq:gs-stage-payment}
\end{equation}
This also covers an incomplete final stage.

We can sum \eqref{eq:gs-one-round} in expectation over all rounds.
Using \eqref{eq:gs-stage-payment} for $j=0,\ldots,\ell-1$ cancels
the estimation terms for stages $1,\ldots,\ell$. The remaining
potential terms from stage $\ell$ are nonpositive. Since
$e_0=-\ts$, \eqref{eq:gs-symmetry} gives
\begin{equation}
    \mathbb E R_n\leq 2\min\{d^2,n\}
             +8\kappa\sum_{t=1}^n\mathbb E\gamma_t .
    \label{eq:gs-stags-reduction}
\end{equation}

Conditioning on each stage's starting history, apply
Lemma~\ref{lem:gs-exploration} to its $m_j$ observed rounds.
If $\ell\geq 1$, the completed lengths double, so that
\[
    \sum_{j=0}^{\ell-1}\sqrt{m_j}
    \leq\sqrt{m_{\ell-1}}\sum_{k=0}^\infty 2^{-k/2}
    \leq (2+\sqrt 2)\sqrt n .
\]
For $\ell=0$ the sum is empty. The last stage adds at most $\sqrt n$.
Thus $\sum_{t=1}^n\mathbb E\gamma_t\leq C_0(3+\sqrt 2)d\sqrt n$.
Substitute this in \eqref{eq:gs-stags-reduction} and use
$\min\{d^2,n\}\leq d\sqrt n$ and
$\kappa=\max\{\sqrt{\pi/2},2\sigma\}\leq 2(1+\sigma)$ to conclude.
\end{proof}

Note: Keeping track of the constants throughout the proof shows
that one may take $C=1800$. No attempt has been made to
optimize this constant.

\section{Proof of Theorem~\ref{thm:onlinegs} (RaGS regret bound)}
\label{app:onlinegs}

\raGSRegret*

We use the one-round inequality \eqref{eq:gs-one-round} and
Lemmas~\ref{lem:gs-estimation} and~\ref{lem:gs-exploration} from
Appendix~\ref{app:stagedgs}. Throughout this section,
$\kappa=\max\{3\sqrt{\pi/2},2\sigma\}$ in the definition of $P$.

\subsection{The candidate estimate before a restart}

Write $(h_t,L_t,b_t)$ for the state just before the Gaussian draw,
$V_t=(L_tL_t^\top)^{-1}$ and $e_t=h_t-\ts$.
A superscript $+$ denotes the state immediately after the regression
update and before the coin at round $t$. Set
\[
    V_t^+=V_t+X_tX_t^\top,\qquad b_t^+=b_t+X_tY_t,\qquad
    M_t=(V_t^+)^{-1}b_t^+,\qquad \widehat e_t=M_t-\ts .
\]

\begin{lemma}[Error of a candidate estimate]
\label{lem:gs-candidate}
For every $t\geq 1$,
\[
    \mathbb E\Psi(\widehat e_t)
    \leq 2\mathbb E P(V_t^+)\leq 2\mathbb E P(V_t).
\]
\end{lemma}

\begin{proof}
We first analyze the precision represented by the updated factor.
For $u=L_t^\top X_t$ and $a=\sqrt{1+u^\top u}$, write
\[
    L_t^+=L_t\left(I_d-\frac{uu^\top}{a(1+a)}\right).
\]
The right multiplier is the identity on $u^\perp$ and has eigenvalue
$1/a$ along nonzero $u$. Its square is $(I_d+uu^\top)^{-1}$, including
when $u=0$. It follows that
\[
    L_t^+(L_t^+)^\top=L_t(I_d+uu^\top)^{-1}L_t^\top
                     =(V_t^+)^{-1}.
\]
In particular, if the coin succeeds, the new mean is exactly $M_t$
because the algorithm computes it before discounting.

Consider an interval between successive restarts beginning at initialization or just after
a successful coin. Let $U$ and $b_0$ be its initial precision and
response vector. We claim that
\begin{equation}
    I_d\preceq U\preceq 4I_d,\qquad \norm{b_0}_2\leq 1 .
    \label{eq:gs-discount}
\end{equation}
Initially $U=I_d$ and $b_0=0$. Within a stretch the precision
increases by positive semidefinite matrices, so if $U\succeq I_d$
then $\norm{L_t^+}_{\mathrm{op}}\leq 1$. On success, the factor
$L_{t+1}=(3I_d+L_t^+)/4$ satisfies, for all $z\in\R^d$,
\[
    \frac12\norm{z}_2
    \leq \frac{3\norm{z}_2-\norm{L_t^+z}_2}{4}
    \leq \norm{L_{t+1}z}_2
    \leq \frac{3\norm{z}_2+\norm{L_t^+z}_2}{4}
    \leq \norm{z}_2 .
\]
Its singular values therefore lie in $[1/2,1]$, giving the asserted
bounds on the next initial precision. Also
$\norm{b_t^+/(1+\norm{b_t^+}_2)}_2\leq 1$.
This proves \eqref{eq:gs-discount} by induction.

For a fixed $t$, condition on the coins through $t-1$. Let $s$ be
the round after the last success before $t$, or $s=1$ if there has
been no success. Condition also on the history at the beginning of
round $s$. With $U=V_s$ and $b_0=b_s$, we have
\begin{align*}
    V_t^+&=U+\sum_{i=s}^t X_iX_i^\top,\\
    \widehat e_t
    &=(V_t^+)^{-1}\left(b_0-U\ts+\sum_{i=s}^t X_iW_i\right).
\end{align*}
The initial bias satisfies
\[
    \norm{U^{-1/2}(b_0-U\ts)}_2
    \leq\norm{U^{-1/2}b_0}_2+\norm{U^{1/2}\ts}_2
    \leq 1+2=3 .
\]
Throughout $s,\ldots,t$ the mean stays fixed and the factor updates
use only the actions. Thus Lemma~\ref{lem:gs-estimation} applies with
$B=3$ and $V=V_t^+$. Averaging over the design, the starting history
and the coins proves the first inequality. The second follows from
$V_t^+\succeq V_t$ and monotonicity of $P$. Both precisions here
precede the discount, so no comparison across a restart is required.
\end{proof}

\subsection{Telescoping the estimation errors over rounds}

Let $C_t$ be the indicator of a successful coin at the end of round
$t$. It is independent of all variables through the observation at
round $t$, including $e_t$ and $\widehat e_t$. Since
$e_{t+1}=(1-C_t)e_t+C_t\widehat e_t$, Lemma~\ref{lem:gs-candidate}
implies
\begin{align}
   \mathbb E\Psi(e_{t+1})
   &=(1-p_t)\mathbb E\Psi(e_t)+p_t\mathbb E\Psi(\widehat e_t)
        \nonumber\\
   &\leq(1-p_t)\mathbb E\Psi(e_t)+2p_t\mathbb E P(V_t).
   \label{eq:gs-recursion}
\end{align}
Here the expectations average over the coin schedule. We shall
condition on the schedule again only when summing the exploration costs.

The perturbation $g_t=L_tG_t$ has conditional covariance $V_t^{-1}$.
Hence \eqref{eq:gs-one-round} with $e=e_t$ gives
\[
    \frac12\mathbb E r_t
    \leq 4\kappa\mathbb E\gamma_t+\mathbb E\Psi(e_t)
                                      -4\mathbb E P(V_t).
\]
Multiply \eqref{eq:gs-recursion} by $w_{t+1}=t+D$ and add these two
inequalities. With $w_t=t+D-1$ and $p_t=2/(t+D)$, the coefficients
satisfy
\[
    1+w_{t+1}(1-p_t)=w_t,\qquad 2w_{t+1}p_t-4=0 .
\]
Thus for $\mathcal L_t=w_t\mathbb E\Psi(e_t)$ we obtain
\[
    \frac12\mathbb E r_t+\mathcal L_{t+1}
    \leq 4\kappa\mathbb E\gamma_t+\mathcal L_t.
\]
Summing over $t=1,\ldots,n$, using $\mathcal L_{n+1}\geq 0$ and
$\mathcal L_1=D\Psi(-\ts)\leq D$ by \eqref{eq:gs-symmetry}, yields
$\mathbb E R_n\leq 2D+8\kappa\sum_{t=1}^n\mathbb E\gamma_t$.
Since $R_n\leq 2n$ and $\gamma_t\geq 0$, we also have
\begin{equation}
    \mathbb E R_n\leq 2\min\{D,n\}
                 +8\kappa\sum_{t=1}^n\mathbb E\gamma_t .
    \label{eq:gs-rags-reduction}
\end{equation}

\subsection{Summing the exploration costs over random intervals}

\begin{lemma}[Lengths of the intervals between restarts]
\label{lem:gs-lengths}
Partition the timeline $\{1,\ldots,n\}$ by placing a boundary after every
$t<n$ for which $C_t=1$, i.e., the mean is updated. If $m_1,\ldots,m_N$ are the resulting
nonempty interval lengths, then
\[
    \mathbb E\sum_{j=1}^N\sqrt{m_j}\leq 5\sqrt n .
\]
\end{lemma}

\begin{proof}
The first interval contributes at most $\sqrt n$. Every other
interval begins after a unique success at some $t<n$.
Let $H_t$ be the number of rounds from $t+1$ up to and including the
next success, truncated at $n$. For $t<s\leq n$, independence gives
\begin{align*}
    \mathbb P(H_t\geq s-t\mid C_t=1)
    &=\prod_{u=t+1}^{s-1}(1-p_u)
      =\prod_{u=t+1}^{s-1}\frac{u+D-2}{u+D}\\
    &=\frac{(t+D-1)(t+D)}{(s+D-2)(s+D-1)} .
\end{align*}
The empty product for $s=t+1$ equals one. Summing these probabilities,
\begin{align*}
    \mathbb E[H_t\mid C_t=1]
    &=(t+D-1)(t+D)\sum_{s=t+1}^{n}
       \left(\frac{1}{s+D-2}-\frac{1}{s+D-1}\right)\\
    &=(t+D)\left(1-\frac{t+D-1}{n+D-1}\right)
      \leq t+D .
\end{align*}
By conditional Jensen and linearity of expectation,
\begin{align*}
    \mathbb E\sum_{j=1}^N\sqrt{m_j}
    &\leq \sqrt n+\sum_{t=1}^{n-1}p_t
                \mathbb E[\sqrt{H_t}\mid C_t=1]\\
    &\leq \sqrt n+2\sum_{t=1}^{n-1}\frac{1}{\sqrt{t+D}}
     \leq 5\sqrt n ,
\end{align*}
where the last inequality uses
$\sum_{t=1}^{n-1}t^{-1/2}\leq\int_0^{n-1}s^{-1/2}\,\mathrm ds$.
\end{proof}

\begin{proof}[Proof of Theorem~\ref{thm:onlinegs}]
Condition on the coins through $n-1$, which determine the intervals
$I_1,\ldots,I_N$ and their lengths. For each $I_j$, condition further
on its starting history. The mean remains constant on $I_j$, the
initial precision satisfies $U\succeq I_d$ by
\eqref{eq:gs-discount}, and each observation adds $X_tX_t^\top$ to
the precision before any discount. The fresh Gaussian draws retain
their law under this conditioning. The factor $L_t$ need not be
symmetric, since the conditional law of $L_tG_t$ depends only on
$L_tL_t^\top=V_t^{-1}$.

Lemma~\ref{lem:gs-exploration} therefore bounds the conditional
expected exploration contribution on $I_j$ by $C_0d\sqrt{m_j}$.
Averaging first over each starting history and then over the coins,
and using Lemma~\ref{lem:gs-lengths}, gives
\[
    \sum_{t=1}^n\mathbb E\gamma_t
    \leq C_0d\,\mathbb E\sum_{j=1}^N\sqrt{m_j}
    \leq 5C_0d\sqrt n .
\]
Finally \eqref{eq:gs-rags-reduction} implies
\[
    \mathbb E R_n
    \leq 2\min\{D,n\}+40C_0\kappa d\sqrt n
    \leq (2\sqrt 2+40C_0\kappa)d\sqrt n ,
\]
since $\min\{D,n\}\leq\sqrt{Dn}$ and $D=d^2+1\leq 2d^2$.
As $\kappa=\max\{3\sqrt{\pi/2},2\sigma\}\leq 4(1+\sigma)$,
this proves the asserted bound for every $n\geq 1$.
\end{proof}

Note: The preceding argument shows that one may take $C=4100$. No attempt has been made to
optimize this constant.

\bibliography{ts-linear}
\bibliographystyle{plainnat}

\end{document}